\documentclass[letterpaper]{article}
\usepackage[preprint]{aaai2027}
\usepackage[hyphens]{url}
\usepackage{graphicx}
\usepackage{natbib}
\usepackage{caption}
\usepackage{amsthm}
\usepackage{amsmath}
\usepackage{amssymb}
\usepackage{pifont}
\usepackage{enumitem}
\usepackage{booktabs}
\usepackage{array}
\usepackage{multirow}
\usepackage{makecell}
\usepackage{algorithm}
\usepackage{algorithmic}

\newcommand{\modelname}{GFM-UIB}
\newcommand{\dslegend}{CR = Cora, CS = CiteSeer, PM = PubMed, Tech = ogbn-Tech, Home = ogbn-Home, Wiki = Wiki-CS, arXiv = ogbn-arXiv.}
\newcommand{\eg}{\textit{e.g.}}
\newtheorem{theorem}{Theorem}
\newtheorem{Lemma}{Lemma}

\title{GFM-UIB: Unlearning for Graph Foundation Models via Information Bottleneck}
\author{
    Junhua Shi\textsuperscript{\rm 1}, Qingyun Sun\textsuperscript{\rm 1}\corresponding, Haonan Yuan\textsuperscript{\rm 2}, Jianxin Li\textsuperscript{\rm 1}
}
\affiliations{
    \textsuperscript{\rm 1}SKLCCSE, School of Computer Science and Engineering, Beihang University, Beijing, China\\
    \textsuperscript{\rm 2}Department of Computer Science and Technology, Tsinghua University, Beijing, China\\
    \{shijunhua, sunqy, lijx\}@buaa.edu.cn, yuanhn@mail.tsinghua.edu.cn
}

\begin{document}

\maketitle

\begin{abstract}
While Graph Foundation Models (\textbf{GFMs}) have achieved notable progress recently, their lack of forgetting capabilities restricts deployment in privacy-sensitive applications. Information Bottleneck (IB) is naturally suited to unlearning: suppressing information specific to the forget set as irrelevant while preserving information relevant to the retain set. Motivated by this, we propose \textbf{\modelname}, a framework for \underline{\textbf{G}}raph \underline{\textbf{F}}oundation \underline{\textbf{M}}odel \underline{\textbf{U}}nlearning via \underline{\textbf{I}}nformation \underline{\textbf{B}}ottleneck. We propose an unlearning information bottleneck objective, which characterizes the trade-off between forgetting and utility preservation. To formalize forgetting, {\modelname} minimizes the mutual information between the deleted data and the model representations, and constructs a contrastive proxy objective to provably control this mutual information, thereby providing a guarantee for reducing residual information leakage. To preserve utility, we retain the mutual information between the representations and the remaining data by anchoring the remaining nodes via knowledge distillation to prevent disruption of the representation space. To achieve efficient unlearning, we update only low-rank adapters in the affected domains, avoiding modification of the shared backbone. Extensive experiments on 7 datasets show that {\modelname} outperforms 5 state-of-the-art graph unlearning baselines in both unlearning effectiveness and downstream utility preservation.
\end{abstract}

\section{Introduction}
\begin{figure}[!t]
  \centering
  \includegraphics[width=0.91\linewidth]{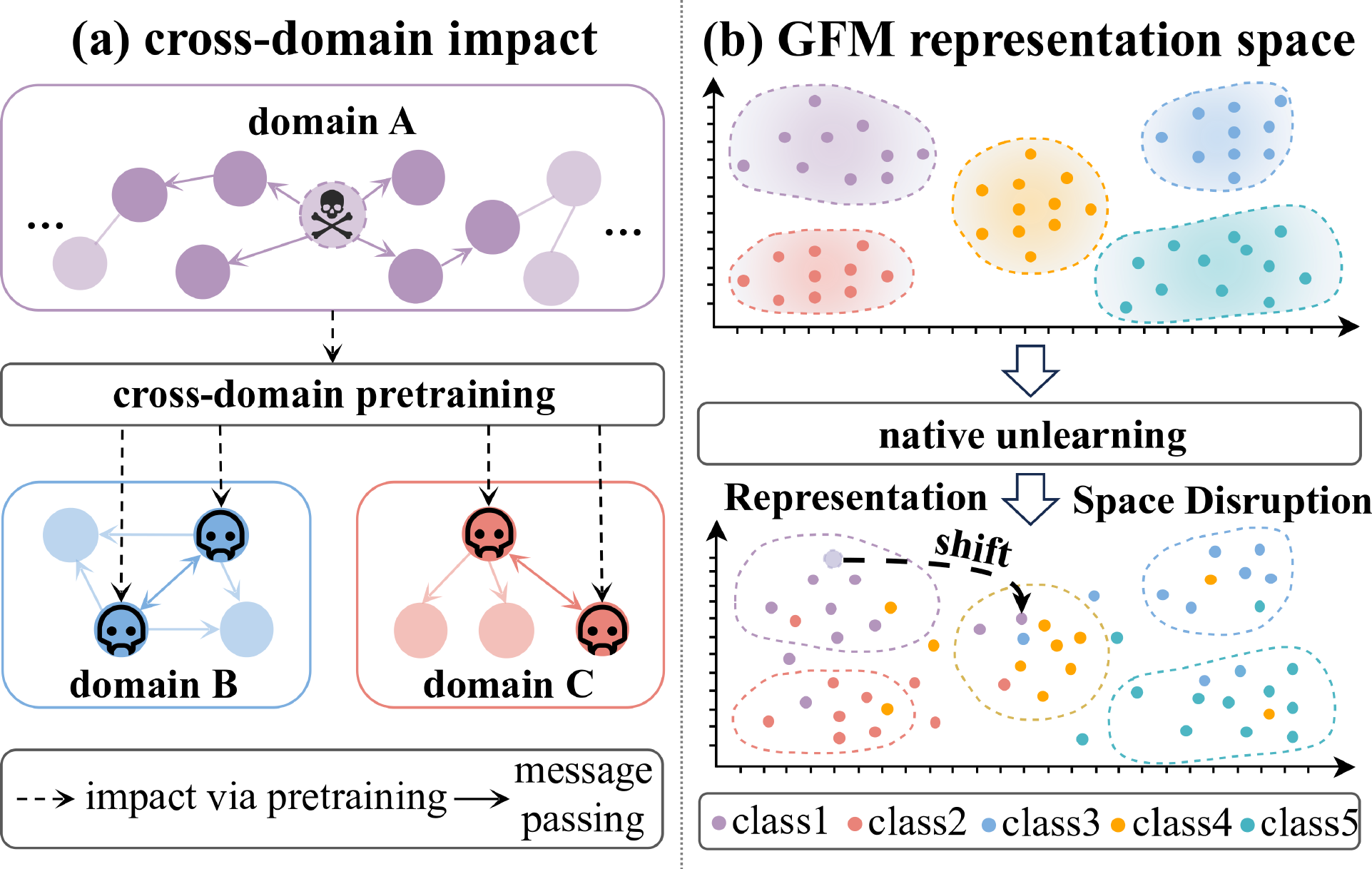}
  \caption{Cross-domain propagation and representation space disruption in GFM unlearning. Deleted-node information spreads across domains via pretraining, and native unlearning disrupts clustering in downstream representations.}
  \label{fig:intro}
\end{figure}

Graph Neural Networks (GNNs) have become an important approach to learning from graph-structured data by jointly modeling node attributes and relational structures~\cite{wu2020comprehensive}.
Unlike conventional GNNs trained independently for specific tasks or datasets~\cite{Hu2020Strategies}, GFMs learn shared structural and semantic knowledge through pretraining across multiple domains, enabling cross-domain transfer and adaptation with limited supervision~\cite{yu2024text, wang2025multidomain, yuan2025how}.
This makes them promising for privacy-sensitive applications such as social networks, where GFMs may need to unlearn specific data due to privacy regulations. However, deleting data from the original graph cannot remove information encoded in shared parameters and representations, which may propagate across domains through the shared backbone.

Existing graph unlearning methods are commonly categorized as exact or approximate.
Exact methods aim to reproduce retraining outcomes but may rely on restricted model formulations~\cite{grapheditor}.
Approximate methods can be further examined according to whether they provide theoretical unlearning guarantees.
Among approximate methods, some establish theoretical guarantees under assumptions, such as convex objectives or linear prediction heads~\cite{cgu}. However, these assumptions limit the representation capacity and applicability of the model.
Other approximate methods support more expressive GNNs trained with non-convex objectives~\cite{gnndelete,megu}, but they provide no theoretical guarantees for unlearning effectiveness.
For most GFMs, generalization relies on cross-domain shared representations learned by expressive encoders through non-convex optimization.
Therefore, providing theoretical guarantees for unlearning without compromising representation capacity remains a key challenge.
Efficiency poses another major obstacle.
Graph partitioning and partial retraining reduce the cost of deletion~\cite{chen2022graph,zhang2024graph}, but updating a shared GFM backbone can still be expensive.

Although numerous unlearning methods have been developed for GNNs, extending them to GFMs presents unique challenges. As shown in Figure~\ref{fig:intro}, cross-domain pretraining can propagate the information to be deleted across different graph domains, making complete erasure more difficult. Meanwhile, directly applying existing unlearning methods to GFMs can disrupt the shared representation space that supports cross-domain generalization. Together, these challenges create a dilemma between \emph{unlearning completeness} and \emph{representation stability}. The key issue is that existing methods are primarily designed for GNNs trained on specific tasks or individual datasets, making it difficult to accurately distinguish the information to be deleted from useful knowledge in the retained data at the representation level.

Unlike post-hoc unlearning for a single trained graph model, GFM unlearning must remove request-specific information from a reusable cross-domain representation without invalidating the foundation model itself, exposing three critical bottlenecks:
\textbf{(1) How to achieve effective unlearning while preserving representation capacity?} The deleted information diffuses through cross-domain pretraining and remains in the model, demanding thorough erasure without sacrificing expressiveness.
\textbf{(2) How to maintain the model's generalization?} The shared representation space is easily disrupted by unconstrained manipulation, degrading downstream utility.
\textbf{(3) How to achieve efficient unlearning?} The massive backbone makes full-parameter unlearning costly and prone to disrupting domain-agnostic patterns.

To address these challenges, we propose \textbf{\modelname}, a robust \underline{\textbf{G}}raph \underline{\textbf{F}}oundation \underline{\textbf{M}}odel \underline{\textbf{U}}nlearning framework empowered by \underline{\textbf{I}}nformation \underline{\textbf{B}}ottleneck. We frame the trade-off between forgetting and utility~\cite{liu2025rethinking} as an information bottleneck~\cite{tishby1999information}. Specifically, to reduce residual information about the deleted data in model representations, we minimize the mutual information between the deleted data and the representations. Since this mutual information is intractable, we construct a contrastive proxy objective. When the required condition holds, the proxy serves as an upper bound on the mutual information, thereby providing provable control over residual information leakage. Otherwise, it remains bounded and does not diverge. To preserve the representation space, we further anchor the retained nodes through knowledge distillation. Meanwhile, the update process is restricted to per-domain low-rank adapters, enabling lightweight and scalable unlearning. Our contributions are:

\begin{itemize}[leftmargin=*]

    \item We formulate the unlearning problem for GFMs and introduce Information Bottleneck theory to provide theoretical guarantees for unlearning effectiveness while preserving the model's representation capacity.

    \item We propose {\modelname}, a lightweight GFM unlearning framework that combines contrastive information erasure with topology information anchoring to preserve generalization. For efficiency, we update only the low-rank adapters in the affected domains.

    \item Experiments on 7 datasets under three unlearning settings demonstrate that, compared with 5 state-of-the-art baselines, {\modelname} achieves strong performance in both unlearning effectiveness and downstream utility preservation.
\end{itemize}
\section{Related Work}
\paragraph{Cross-Domain Graph Foundation Models.}
GFMs~\cite{liu2025graph} transfer knowledge via joint pretraining~\cite{zhao2024all} or a unified task interface~\cite{liu2024one}. Shared vocabularies encode computation trees~\cite{wang2024gft}, trees and cycles in Riemannian space~\cite{sun2025riemanngfm}, or subgraph patterns~\cite{yuangraver}. SAMGPT uses prompts for domain adaptation~\cite{samgpt2025}. DyGFM separates shared semantics from domain-specific dynamics~\cite{yuan2026dygfm}, while RAG-GFM retrieves text and graph motifs from external stores~\cite{yuan2026rag}. The shared representations that enable transfer also allow deleted information to persist across domains.

\paragraph{Graph Unlearning.}
Graph unlearning methods include parameter projection~\cite{projector}, influence functions~\cite{wu2023gif}, community-based updates~\cite{li2025community}, and corrective unlearning~\cite{kolipaka2025cognac}. Certified methods cover edge deletion~\cite{wu2023certified} and broader deletion requests~\cite{dong2024idea,scalegun}. Benchmarks examine forgetting, utility, and efficiency~\cite{fan2026opengu,jaingraph}, while membership inference can expose residual leakage~\cite{zhang2026imprint}. Most evaluations focus on a single graph. In GFMs, deleting data in one domain can affect others, so unlearning must preserve transfer across domains.

\paragraph{Information Bottleneck and Machine Unlearning.}
The information bottleneck preserves task-relevant information under compression~\cite{alemi2017deep}. Applications include structured features~\cite{yang2025structured}, graph prototypes~\cite{seo2023interpretable}, temporal graphs~\cite{seo2024self}, and molecular graph pretraining~\cite{lee2025pre}. SA$^{2}$GFM uses structure-guided compression for robust transfer~\cite{shi2026sa2gfm}. UIB unlearns systematic patterns and biases~\cite{han2024uib}. We aim to remove the influence of deleted data across domains while preserving information about retained nodes.
\section{Preliminary}
\label{sec:preliminary}
\textbf{Notation.}
For a graph $G=(\mathcal{V},\mathcal{E})$ with $N=|\mathcal{V}|$ nodes, let $\mathbf{A}\in\{0,1\}^{N\times N}$ denote its adjacency matrix, $\mathbf{X}\in\mathbb{R}^{N\times d_i}$ its node features, and $\mathbf{Z}\in\mathbb{R}^{N\times d}$ its node representations. Here $d_i$ and $d$ are the input and embedding dimensions. For domain $k\in\{1,\ldots,K\}$, we denote the source graph by $G_k^S=(\mathcal{V}_k,\mathcal{E}_k)$, or $G_k$ for short. Domain-specific projections map heterogeneous features into a shared input space.

\textbf{Problem Setting.}
\modelname~uses contrastive pretraining on $K$ source graphs to learn a shared encoder $\boldsymbol{\theta}^{\star}$, domain prompts $p_k$, and adapters $\Delta_k$, followed by few-shot fine-tuning on a target graph. We write $\boldsymbol{\Theta}=(\boldsymbol{\theta}^{\star},\{p_k\},\{\Delta_k\})$. Let $D_f$ denote the nodes, edges, or node features to forget and $D_r$ the remaining data. Unlearning updates $\mathcal{M}_{\boldsymbol{\Theta}}$ to $\mathcal{M}_{\boldsymbol{\Theta}'}$ to remove the influence of $D_f$ while preserving knowledge of $D_r$ and downstream generalization. Ideally, $\mathcal{M}_{\boldsymbol{\Theta}'}$ approximates the model $\mathcal{M}_{\boldsymbol{\Theta}_r}$ retrained on $D_r$ while requiring substantially less computation.
\begin{figure*}[!t]
  \centering
\includegraphics[width=0.98\textwidth,keepaspectratio]{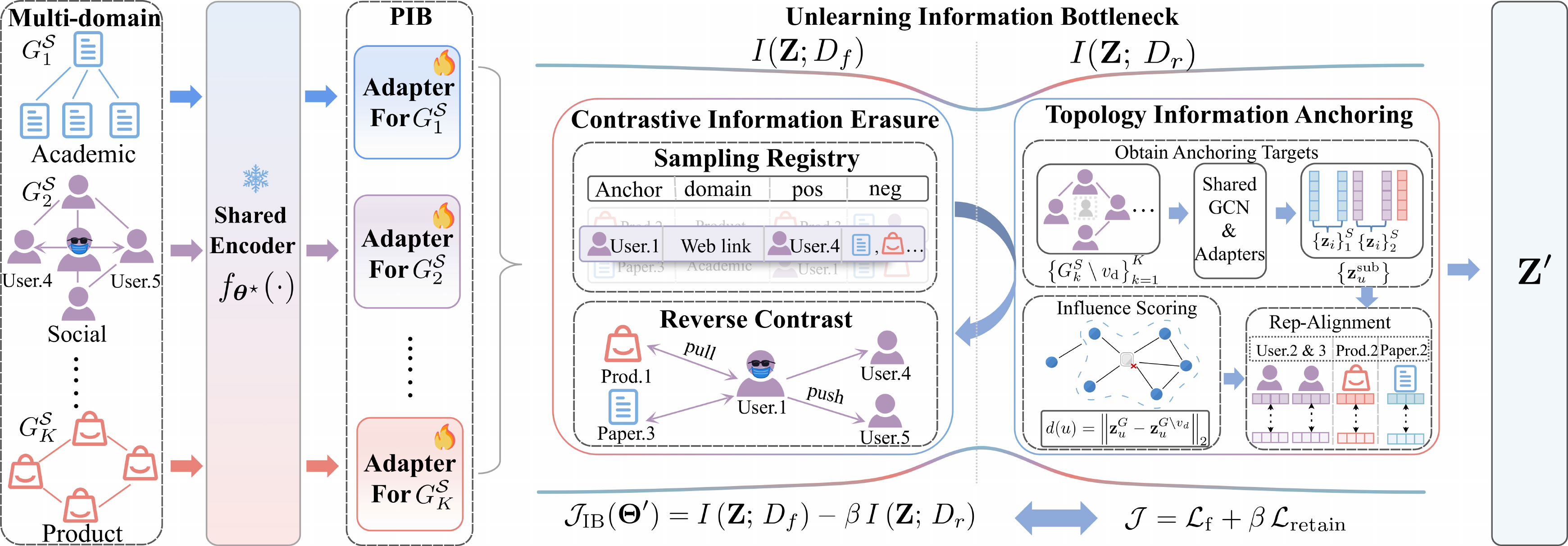}
  \caption{Overview of \modelname. After pretraining, the shared GFM backbone is frozen. For each request, Contrastive Information Erasure unlearns the target data, Topology Information Anchoring preserves affected retained-node representations, and Parametric Information Bottleneck (PIB) restricts parameter updates to the low-rank adapters.}
  \label{fig:framework}
\end{figure*}

\section{Proposed Framework: \modelname}
\label{sec:framework}
Figure~\ref{fig:framework} illustrates \modelname.
It addresses the three challenges of unlearning completeness, representation stability, and update efficiency through three coordinated operations on a frozen encoder.
Rather than editing the pre-trained encoder, it freezes the shared backbone $\boldsymbol{\theta}^{\star}$ and all domain prompts $\{p_k\}$, confining unlearning updates to the per-domain low-rank adapter $\Delta_k$, the sole trainable component. This preserves domain-agnostic knowledge for cross-domain transfer and replaces global re-optimization with a small adapter correction. For a node $v\in\mathcal{V}_k$, the shared encoder $f_{\boldsymbol{\theta}^{\star}}$ produces $\mathbf{h}_v=f_{\boldsymbol{\theta}^{\star}}(v)$, which the adapter corrects via a residual ELU:

\begin{equation}
\mathbf{z}_v=\operatorname{ELU}\!\left(\mathbf{h}_v+\Delta_k(\mathbf{h}_v)\right),
\label{eq:adapter_representation}
\end{equation}
where $\sigma$ is a nonlinear activation and $\Delta_k$ denotes the bottleneck adapter with the following form:
\begin{equation}
\begin{aligned}
\Delta_k(\mathbf{h})
&=\mathbf{W}_k^{\mathrm{up}}\,\sigma\!\left(\mathbf{W}_k^{\mathrm{down}}\mathbf{h}\right),\\
\mathbf{W}_k^{\mathrm{down}}&\in\mathbb{R}^{r\times d},
\quad
\mathbf{W}_k^{\mathrm{up}}\in\mathbb{R}^{d\times r},
\quad r\ll d.
\end{aligned}
\label{eq:adapter_struct}
\end{equation}
Here, $\mathbf{h}$ denotes the shared encoder embedding, and $\mathbf{z}$ is the adapter-corrected representation used by Contrastive Information Erasure and Topology Information Anchoring. The Parametric Information Bottleneck restricts adapter updates to a rank-$r$ subspace for parameter-efficient unlearning.
\subsection{Unlearning Information Bottleneck Objective}
Unlearning must minimize information about the forgetting set $D_f$ in $\mathbf{Z}$ while preserving information about the retained set $D_r$.
These goals compete because deleted and retained nodes share contrastive pairs, message-passing paths, and a common cross-domain representation space. We first impose a lower bound on retained information. We then use the Lagrangian of this constrained problem to derive the following unlearning information bottleneck objective:
\begin{equation}
\begin{aligned}
\min_{\{\Delta_k\}}\ I(\mathbf{Z};D_f)\ \ &\text{s.t.}\ \ I(\mathbf{Z};D_r)\geq I_0-\epsilon\\
\Longrightarrow\quad
&\mathcal{J}_{\mathrm{IB}}=I(\mathbf{Z};D_f)-\beta\,I(\mathbf{Z};D_r),
\end{aligned}
\label{eq:rep_uib}
\end{equation}
Here, $\beta>0$ balances forgetting and utility, $I_0$ denotes retained information before unlearning, and $\epsilon$ the allowed information loss. Contrastive Information Erasure replaces the intractable $I(\mathbf{Z};D_f)$ with a contrastive surrogate, Topology Information Anchoring preserves $I(\mathbf{Z};D_r)$ by anchoring retained representations, and Parametric Information Bottleneck restricts all gradients to the low-rank adapters.

\subsection{Contrastive Information Erasure}
\label{sec:cie}
Contrastive Information Erasure addresses the forgetting term $I(\mathbf{Z};D_f)$ in Eq.~\eqref{eq:rep_uib} by erasing the pre-training trace of a deleted node $v_d$. Pre-training assigns $v_d$ a fixed \emph{contrastive footprint} $\mathcal{F}(v_d)=\mathcal{F}^{+}\cup\mathcal{F}^{-}\cup\mathcal{F}^{-}_{\mathrm{cross}}$, where $\mathcal{F}^{+}$ contains one intra-domain positive, $\mathcal{F}^{-}$ contains intra-domain negatives, and $\mathcal{F}^{-}_{\mathrm{cross}}=\bigcup_{j\neq k}\mathcal{F}^{-,j}$ collects cross-domain negatives from domains $j\neq k$, with $|\mathcal{F}^{+}|=1$ and $|\mathcal{F}^{-}|+|\mathcal{F}^{-}_{\mathrm{cross}}|=M$ total negatives. This footprint provides a localized handle for removing $v_d$'s trace without revisiting unrelated comparisons. Let $s_u:=\cos(\mathbf{z}_{v_d},\mathbf{z}_u)$ denote the cosine similarity between $v_d$ and node $u$.

\paragraph{Bounded surrogate.}
We use the CLUB framework~\cite{cheng2020club} to construct a contrastive surrogate $I_{\mathrm{vCLUB}}$ for the intractable $I(\mathbf{Z};D_f)$. We fix the conditional $q(\cdot\mid\mathbf{z})$ to a softmax over cosine similarities. This ties the surrogate to the geometry learned during pre-training without training an auxiliary critic during unlearning:
\begin{equation}
\begin{aligned}
q(v\mid\mathbf{z})
&=
\frac{\exp\!\big(\bar{s}_{\mathrm{con}}(v,\mathbf{z})/\tau\big)}
{\displaystyle\sum_{v'\in\mathcal{V}}\exp\!\big(\bar{s}_{\mathrm{con}}(v',\mathbf{z})/\tau\big)},\\
\bar{s}_{\mathrm{con}}(v,\mathbf{z})
&=\bar{s}^{+}(v,\mathbf{z})-\bar{s}^{-}(v,\mathbf{z}),
\end{aligned}
\label{eq:q_def}
\end{equation}
where $\tau$ is the contrastive temperature, and $\bar{s}^{+}$ and $\bar{s}^{-}$ are the mean similarities for positive and negative pairs in the footprint, respectively. The resulting surrogate is
\begin{equation}
\begin{aligned}
I_{\mathrm{vCLUB}}(\mathbf{Z};D_f)=\;
&\mathbb{E}_{p(\mathbf{z},v_d)}\!\big[\log q(v_d\mid \mathbf{z})\big]\\
-\;&\mathbb{E}_{p(\mathbf{z})p(v_d)}\!\big[\log q(v_d\mid \mathbf{z})\big].
\end{aligned}
\label{eq:vclub}
\end{equation}
Under a uniform prior $\pi(v_d)$ over deletion nodes, the log-partition $\log Z(\mathbf{z})$ cancels, leaving a closed form that we can differentiate with respect to each similarity:
\begin{equation}
\begin{aligned}
I_{\mathrm{vCLUB}}
=\frac{1}{\tau}\!\Big(
&\mathbb{E}_{p(\mathbf{z},v_d)}
\big[\bar{s}_{\mathrm{con}}(v_d,\mathbf{z})\big]\\
&-\mathbb{E}_{p(\mathbf{z})\pi(v_d)}
\big[\bar{s}_{\mathrm{con}}(v_d,\mathbf{z})\big]\Big).
\end{aligned}
\label{eq:ivclub_closed}
\end{equation}
\begin{theorem}[Controlled surrogate]
\label{thm:controlled}
$I_{\mathrm{vCLUB}}(\mathbf{Z};D_f)$ satisfies at least one of:
\begin{equation}
\begin{cases}
I(\mathbf{Z};D_f)\le I_{\mathrm{vCLUB}}(\mathbf{Z};D_f), & \text{(A)}\\[4pt]
\big|I(\mathbf{Z};D_f)-I_{\mathrm{vCLUB}}(\mathbf{Z};D_f)\big|<\varepsilon(\tau), & \text{(B)}
\end{cases}
\label{eq:dichotomy}
\end{equation}
Here $\varepsilon(\tau)$ is a finite, explicit constant depending only on the node count $N$ and temperature $\tau$.
\end{theorem}

\paragraph{Unlearning loss.}
The pre-training objective on node $v_d$'s footprint is a specially designed InfoNCE:
\begin{equation}
\mathcal{L}_{\mathrm{pre}}(v_d)=
-\log\frac{\displaystyle\sum_{u\in\mathcal{F}^{+}}\exp(s_u/\tau)}
{\displaystyle\sum_{u\in\mathcal{F}^{-}}\exp(s_u/\tau)}.
\label{eq:pretrain_nce}
\end{equation}
To reduce the surrogate, we \emph{reverse} the contrastive objective on the deletion footprint:
\begin{equation}
\mathcal{L}_{\mathrm{f}}=
-\log\frac{\sum_{u\in\mathcal{F}^{-}}\exp(s_{u}/\tau)}
{\sum_{u\in\mathcal{F}^{+}}\exp(s_{u}/\tau)}
\;-\;\lambda_{\mathrm{cross}}\!\!\sum_{u\in\mathcal{F}^{-}_{\mathrm{cross}}}\! s_{u}.
\label{eq:forget}
\end{equation}
The first term dissolves the local contrastive cluster that made $v_d$ identifiable. The second term treats cross-domain negatives separately, and $\lambda_{\mathrm{cross}}$ sets how strongly the cross-domain trace is scrubbed. Gradients update only the adapter $\Delta_k$ for the domain of $v_d$ and the adapters $\Delta_j$ for domains that supplied cross-domain negatives during pre-training.

\paragraph{Bridging loss and surrogate.}
$\mathcal{L}_{\mathrm{f}}$ and $I_{\mathrm{vCLUB}}$ share the similarity coordinates $\{s_u\}$, split into $s_u^{+}$ and $s_u^{-}$. As summarized in Table~\ref{tab:comono}, their partial derivatives share identical signs on every coordinate.

\begin{table}[t]
\centering
\begin{tabular}{ccc}
\toprule
Coordinate & $\partial\mathcal{L}_{\mathrm{f}}$ & $\partial I_{\mathrm{vCLUB}}$ \\
\midrule
$s_u^{+}$ (original positive) & $>0$ & $\ge 0$ \\
$s_u^{-}$ (original negative; intra/cross) & $<0$ & $\le 0$ \\
\bottomrule
\end{tabular}
\caption{Sign agreement of the partials of $\mathcal{L}_{\mathrm{f}}$ and $I_{\mathrm{vCLUB}}$ on the shared similarity coordinates.}
\label{tab:comono}
\end{table}

\begin{theorem}[Co-monotonicity]
\label{thm:comono}
The partial derivatives of $\mathcal{L}_{\mathrm{f}}$ and $I_{\mathrm{vCLUB}}$ have the same sign for each similarity coordinate shared by the two objectives.
\end{theorem}
Together, the two theorems show that coordinate-wise descent of $\mathcal{L}_{\mathrm{f}}$ also decreases $I_{\mathrm{vCLUB}}$, linking the reversed contrastive loss to the information that the learned representations retain about the deleted data.

\subsection{Topology Information Anchoring}
\label{sec:tia}

Topology Information Anchoring realizes the retention term $I(\mathbf{Z};D_r)$ in Eq.~\eqref{eq:rep_uib}, by anchoring affected retained nodes to the positions they should occupy once $v_d$ is deleted. Anchoring to the deleted-graph target rather than the original graph avoids preserving information that still contains $v_d$. This directly minimizes representation drift in $\mathbf{z}$-space through the weighted anchoring loss $\mathcal{L}_{\mathrm{retain}}$ in Eq.~\eqref{eq:retain_loss}.

\paragraph{Affected Node Set.}
Deleting $v_d$ disturbs its footprint $\mathcal{F}(v_d)$ and its $L$-hop neighborhood $\mathcal{N}_L(v_d)$. The topological effect is not uniform because nearby nodes usually shift more than distant ones. We measure each node's susceptibility by its representation drift in $\mathbf{z}$-space:
\begin{equation}
d(u)=\left\|\mathbf{z}_u^{G}-\mathbf{z}_u^{G\setminus v_d}\right\|_2.
\label{eq:representation_drift}
\end{equation}
We obtain $\mathbf{z}_u^{G}$ and $\mathbf{z}_u^{G\setminus v_d}$ from frozen forward passes and normalize the drifts into soft importance weights:
\begin{equation}
\widetilde{d}(u)=\frac{d(u)}{\displaystyle\sum_{u'\in\mathcal{N}_L(v_d)}d(u')},
\qquad u\in\mathcal{N}_L(v_d).
\label{eq:norm_weight}
\end{equation}
The affected set contains all nodes in the footprint and all other nodes in the perturbed neighborhood:
\begin{equation}
\begin{aligned}
\mathcal{A}(v_d)&=\mathcal{F}(v_d)\cup\mathcal{A}_{\mathrm{topo}},\\[2pt]
\mathcal{A}_{\mathrm{topo}}&=\mathcal{N}_L(v_d)\setminus\mathcal{F}(v_d).
\end{aligned}
\label{eq:affected_node_set}
\end{equation}

\paragraph{Anchoring Target.}
Each affected node is anchored to where it should sit once $v_d$ is gone. This aligns Topology Information Anchoring with the retraining reference rather than merely preserving the pre-unlearning representation. We compute the frozen target $\mathbf{z}_u^{\mathrm{sub}}$ in the same forward pass on the subgraph after removing $v_d$:
\begin{equation}
\mathbf{z}_u^{\mathrm{sub}}
=\operatorname{ELU}\!\Big(\mathbf{h}_u^{G\setminus v_d}
+\Delta_{\operatorname{dom}(u)}^{\mathrm{frozen}}\!\big(\mathbf{h}_u^{G\setminus v_d}\big)\Big)
=\mathbf{z}_u^{G\setminus v_d}.
\label{eq:anchor_target}
\end{equation}
Here $\operatorname{dom}(u)$ denotes the domain containing node $u$, and the superscript ``frozen'' indicates that we compute the target without tracking gradients through the adapter.

\paragraph{Anchoring Loss.}
We assign equal weights to footprint nodes and use $\widetilde{d}(u)$ to weight each remaining neighbor by the change in its representation after deletion:
\begin{equation}
\begin{aligned}
\mathcal{L}_{\mathrm{retain}}={}&
\frac{1}{|\mathcal{F}(v_d)|}\sum_{u\in\mathcal{F}(v_d)}\big\|\mathbf{z}_u-\mathbf{z}_u^{\mathrm{sub}}\big\|_2^2\\
&+\lambda_{\mathrm{topo}}\sum_{u\in\mathcal{A}_{\mathrm{topo}}}\widetilde{d}(u)\,\big\|\mathbf{z}_u-\mathbf{z}_u^{\mathrm{sub}}\big\|_2^2,
\end{aligned}
\label{eq:retain_loss}
\end{equation}
where $\mathbf{z}_u=\operatorname{ELU}(\mathbf{h}_u^{G}+\Delta_{\operatorname{dom}(u)}(\mathbf{h}_u^{G}))$ is trainable, $\mathbf{z}_u^{\mathrm{sub}}$ is constant, and $\lambda_{\mathrm{topo}}>0$ balances the two groups. Minimizing $\mathcal{L}_{\mathrm{retain}}$ pins affected representations to post-deletion targets, with overall strength governed by $\beta$.

\subsection{Parametric Information Bottleneck}
\label{sec:pib}

\paragraph{Parametric Information Bottleneck.}
Parametric Information Bottleneck instantiates the parameter-space restriction in Eq.~\eqref{eq:rep_uib}. It restricts gradients to the low-rank adapters and freezes every remaining parameter:
\begin{equation}
\begin{aligned}
\Delta_k&\leftarrow\Delta_k-\eta\nabla_{\Delta_k}\mathcal{J},\\
\Delta_j&\leftarrow\Delta_j-\eta\nabla_{\Delta_j}\mathcal{J},
\quad\forall j:\mathcal{F}^{-,j}\neq\varnothing,
\end{aligned}
\label{eq:adapter_update}
\end{equation}
where $\mathcal{J}$ is defined in Eq.~\eqref{eq:overall_objective}, $\eta$ is the learning rate, and all unaffected parameters stay frozen. The low-rank adapter realizes the IB compression term by limiting the update bandwidth to the column space of $\mathbf{W}^{\mathrm{up}}$:
\begin{equation}
\Delta_k(\mathbf{h})\in\operatorname{col}\!\big(\mathbf{W}_k^{\mathrm{up}}\big)\;\;\forall\,\mathbf{h},
\qquad
\dim\operatorname{col}\!\big(\mathbf{W}_k^{\mathrm{up}}\big)\le r.
\label{eq:subspace_dim}
\end{equation}
Here $\operatorname{col}(\cdot)$ denotes the column space, so at most $r$ independent directions of $\mathbb{R}^{d}$ can be altered. This narrow channel limits collateral disruption to retained representations while still allowing the affected domain to absorb the deletion correction.
Domains absent from the footprint receive no update path. Let $K_{\mathrm{aff}}$ denote the number of domains represented in the deletion footprint. A request therefore trains $\mathcal{O}(K_{\mathrm{aff}}dr)$ adapter parameters and leaves the $\mathcal{O}(L_{\mathrm{g}}d^2)$ parameters of the shared backbone frozen.

\paragraph{Overall Objective.}
Combining Contrastive Information Erasure, which reduces the surrogate for the forgetting term in Eq.~\eqref{eq:rep_uib}, with Topology Information Anchoring, which anchors the representations, yields the following tractable objective for updating the affected adapters:
\begin{equation}
\mathcal{J}
=\mathcal{L}_{\mathrm{f}}
+\beta\mathcal{L}_{\mathrm{retain}}
\;\;\text{over}\;\;
\{\Delta_k\}\cup\{\Delta_j\}_{j\in\mathrm{cross}}.
\label{eq:overall_objective}
\end{equation}
Here, $j\in\mathrm{cross}$ indexes domains in the cross-domain deletion footprint, and $\beta$ balances forgetting and utility. Parametric Information Bottleneck confines optimization to the affected adapters and nodes.

\subsection{Complexity Analysis}
\label{sec:complexity_analysis}
Let $f$ be an $L_{\mathrm{g}}$-layer GNN with hidden dimension $d$ and adapter rank $r\ll d$. The affected computation subgraphs contain $n_{\mathrm{aff}}$ nodes and $m_{\mathrm{aff}}$ edges. We distinguish the one-time cost of preparing a deletion request from the recurring cost of each adapter update.

\textbf{Request preparation.}
We run the frozen encoder twice, once on the original subgraph and once after deletion. The two passes cost $\mathcal{O}(L_{\mathrm{g}}m_{\mathrm{aff}}d+L_{\mathrm{g}}n_{\mathrm{aff}}d^2)$ up to a constant factor. We cache the encoder outputs from both passes and reuse them at each optimization step.

\textbf{Adapter updates.}
Each step evaluates the affected adapters and local losses at a cost of $\mathcal{O}((|\mathcal{A}(v_d)|+K_{\mathrm{aff}})dr+(|\mathcal{A}(v_d)|+|\mathcal{F}(v_d)|)d)$. The first term accounts for the low-rank adapters, and the second covers the anchoring and contrastive losses. Backpropagation updates only the $\mathcal{O}(K_{\mathrm{aff}}dr)$ parameters of the affected adapters.

A full retraining epoch costs $\mathcal{O}(L_{\mathrm{g}}|\mathcal{E}|d+L_{\mathrm{g}}|\mathcal{V}|d^2)$ and requires backpropagation through all layers of the shared backbone. In \modelname, encoder depth affects request preparation, but subsequent steps reuse the cached representations and avoid full-graph backpropagation.
\section{Experiment}
\label{sec:exp}
We evaluate \modelname~through five research questions:
\begin{itemize}[leftmargin=*]
    \item \textit{\textbf{RQ1:}} How well does \modelname~preserve downstream utility when data are removed from a source graph?
    \item \textit{\textbf{RQ2:}} How effectively does \modelname~remove the influence of deleted data across graph domains?
    \item \textit{\textbf{RQ3:}} How efficient is the unlearning of \modelname?
    \item \textit{\textbf{RQ4:}} How sensitive is \modelname~to key hyperparameters?
    \item \textit{\textbf{RQ5:}} How does each module contribute?
\end{itemize}

\subsection{Experimental Settings}
\subsubsection{Datasets.}
To highlight multi-domain pre-training, we use \textbf{seven} benchmark datasets from \textbf{three} domains:
\begin{itemize}[leftmargin=*]
    \item \textbf{Citation:} \texttt{Cora} \cite{mccallum2000automating}, \texttt{CiteSeer} \cite{giles1998citeseer}, \texttt{PubMed} \cite{sen2008collective}, \texttt{ogbn-arXiv} \cite{hu2020open}.
    \item \textbf{Products:} \texttt{ogbn-Tech}, \texttt{ogbn-Home} \cite{hu2020open}.
    \item \textbf{Web Page:} \texttt{Wiki-CS} \cite{mernyei2020wikics}.
\end{itemize}

\subsubsection{Unlearning Setup.}

We construct unlearning requests by deleting about \textbf{5\%} of the pre-training data, under \textbf{three} granularities: node deletion (Node), edge deletion (Edge), and node-feature masking (Node-Feat), each corresponding to an independently constructed set. For each set, the model retrained from scratch on the remaining data (\textbf{Retrain}) is the standard reference for unlearning quality.

\subsubsection{Baselines.}
We compare with \textbf{five} representative graph unlearning methods spanning certified and heuristic families: \texttt{GA} (Gradient Ascent), \texttt{GNNDelete} \cite{gnndelete}, \texttt{ScaleGUN} \cite{scalegun}, \texttt{GraphEditor} \cite{grapheditor}, and \texttt{MEGU} \cite{megu}. All methods use the same deletion sets and unified evaluation protocol, and are adapted to the same multi-domain pre-trained backbone. For utility evaluation, \texttt{GraphEditor} and \texttt{GNNDelete} are omitted, as by design they act only on the pre-training task head and do not alter downstream node representations.

\begin{table*}[!t]
\centering
\newcommand{\std}[1]{$\pm$#1}
\newcommand{\bestcell}[1]{\textbf{#1}}
\newcommand{\secondcell}[1]{\underline{#1}}
\small
\setlength{\tabcolsep}{1.45mm}
\begin{tabular}{l l ccccccc}
\toprule
& & \multicolumn{4}{c}{Cross-Dataset} & \multicolumn{3}{c}{Cross-Domain} \\
\cmidrule(lr){3-6} \cmidrule(lr){7-9}
\textbf{Deletion} & \textbf{Targets} & CR & CS & PM & Tech & Home & Wiki & arXiv \\
& \textbf{Source} & \makecell{CS, PM,\\Home, Wiki} & \makecell{CR, PM,\\Home, Wiki} & \makecell{CR, CS,\\Home, Wiki} & \makecell{CR, CS, PM,\\Home, Wiki} & \makecell{CR, CS,\\PM, Wiki} & \makecell{CR, CS,\\PM, Home} & \makecell{Home,\\Tech} \\
\midrule
--- & Ori & 48.17\std{2.31} & 41.86\std{1.82} & 53.83\std{1.52} & 76.61\std{3.99} & 67.41\std{2.23} & 48.25\std{2.63} & 47.46\std{2.81} \\
\midrule
\multirow{5}{*}{\makecell{Node}}
& Retrain         & 47.19\std{2.05} & 40.24\std{1.60} & 52.89\std{2.18} & 72.70\std{3.13} & 68.61\std{2.46} & 46.94\std{2.66} & 46.17\std{2.69} \\
& Gradient Ascent & \bestcell{0.16} & 1.80 & \secondcell{0.88} & \bestcell{0.79} & \secondcell{1.17} & 1.32 & 1.08 \\
& ScaleGUN        & 0.50 & 1.51 & 1.01 & 3.89 & \bestcell{1.14} & \secondcell{1.16} & 1.23 \\
& MEGU            & 0.64 & \secondcell{1.02} & 1.00 & 3.71 & 1.23 & 1.33 & \secondcell{0.98} \\
& \textbf{\modelname~(ours)} & \secondcell{0.46} & \bestcell{0.66} & \bestcell{0.23} & \secondcell{3.22} & 2.00 & \bestcell{0.68} & \bestcell{0.29} \\
\midrule
\multirow{5}{*}{\makecell{Edge}}
& Retrain         & 46.76\std{2.09} & 39.73\std{1.52} & 52.39\std{2.05} & 76.19\std{5.58} & 63.54\std{2.46} & 46.31\std{2.45} & 42.71\std{2.72} \\
& Gradient Ascent & \bestcell{0.38} & \secondcell{1.81} & 1.55 & \secondcell{0.21} & \secondcell{3.52} & 1.93 & 4.59 \\
& ScaleGUN        & 0.75 & \bestcell{1.44} & 1.99 & 3.01 & 4.07 & 1.89 & 4.19 \\
& MEGU            & 1.53 & 2.13 & \secondcell{0.80} & 2.14 & 4.55 & \secondcell{1.80} & \bestcell{3.74} \\
& \textbf{\modelname~(ours)} & \secondcell{0.55} & 3.32 & \bestcell{0.22} & \bestcell{0.18} & \bestcell{2.83} & \bestcell{0.44} & \secondcell{3.87} \\
\midrule
\multirow{5}{*}{\makecell{Feat}}
& Retrain         & 47.08\std{1.84} & 42.26\std{1.76} & 51.96\std{1.87} & 74.26\std{4.75} & 65.11\std{3.31} & 45.64\std{2.56} & 43.92\std{2.57} \\
& Gradient Ascent & 0.69 & 1.41 & 1.96 & 2.52 & \secondcell{2.28} & \secondcell{2.30} & 3.18 \\
& ScaleGUN        & \bestcell{0.03} & \secondcell{0.57} & 2.33 & 3.88 & \secondcell{2.28} & 2.48 & 3.48 \\
& MEGU            & 1.50 & \bestcell{0.22} & \secondcell{1.00} & \secondcell{2.04} & 3.27 & 2.80 & \bestcell{1.53} \\
& \textbf{\modelname~(ours)} & \secondcell{0.12} & 1.77 & \bestcell{0.89} & \bestcell{1.78} & \bestcell{1.33} & \bestcell{1.72} & \secondcell{2.37} \\
\bottomrule
\end{tabular}
\caption{1-shot classification ($\sim$5\% deletion). Ori and Retrain show accuracy (\%). Other rows show gaps to Retrain in percentage points. Bold and underlining mark the smallest and second-smallest gaps, respectively. \dslegend{}}
\label{tab:RQ1_1}
\end{table*}
\begin{table*}[!t]
\centering
\small
\setlength{\tabcolsep}{1.55mm}
\begin{tabular}{l ccccccc ccccccc}
\toprule
& \multicolumn{7}{c}{\textbf{MIA}} & \multicolumn{7}{c}{\textbf{UIA}} \\
\cmidrule(lr){2-8} \cmidrule(lr){9-15}
& \multicolumn{4}{c}{Cross-Dataset} & \multicolumn{3}{c}{Cross-Domain}
& \multicolumn{4}{c}{Cross-Dataset} & \multicolumn{3}{c}{Cross-Domain} \\
\cmidrule(lr){2-5} \cmidrule(lr){6-8} \cmidrule(lr){9-12} \cmidrule(lr){13-15}
\textbf{Target} & CR & CS & PM & Tech & Home & Wiki & arXiv & CR & CS & PM & Tech & Home & Wiki & arXiv \\
\midrule
Ori & 0.672 & 0.729 & 0.722 & 0.671 & 0.689 & 0.707 & 0.686 & 0.684 & 0.721 & 0.688 & 0.679 & 0.692 & 0.698 & 0.696 \\
Retrain & 0.547 & 0.504 & 0.519 & 0.535 & 0.532 & 0.538 & 0.508 & 0.542 & 0.515 & 0.534 & 0.520 & 0.515 & 0.509 & 0.568 \\
\midrule
Gradient Ascent & 0.628 & 0.623 & 0.725 & 0.639 & 0.655 & 0.664 & 0.552 & 0.663 & 0.661 & 0.644 & 0.666 & 0.677 & 0.682 & 0.685 \\
GNNDelete & 0.625 & 0.590 & 0.695 & 0.607 & 0.626 & 0.641 & 0.548 & 0.647 & 0.632 & 0.635 & 0.649 & 0.658 & 0.662 & 0.664 \\
GraphEditor & 0.616 & 0.603 & 0.675 & 0.608 & 0.610 & 0.703 & 0.595 & 0.624 & 0.610 & \underline{0.563} & 0.629 & 0.642 & 0.643 & 0.641 \\
ScaleGUN & 0.562 & \underline{0.542} & \underline{0.634} & \underline{0.551} & \underline{0.574} & \underline{0.589} & \underline{0.528} & 0.603 & 0.595 & 0.639 & 0.602 & 0.619 & 0.621 & 0.615 \\
MEGU & \textbf{0.548} & 0.571 & 0.670 & 0.584 & 0.605 & 0.624 & 0.537 & \textbf{0.544} & \underline{0.546} & 0.679 & \underline{0.552} & \underline{0.548} & \underline{0.555} & \underline{0.605} \\
\midrule
\textbf{\modelname} & \underline{0.553} & \textbf{0.522} & \textbf{0.518} & \textbf{0.537} & \textbf{0.534} & \textbf{0.539} & \textbf{0.512} & \underline{0.562} & \textbf{0.513} & \textbf{0.535} & \textbf{0.522} & \textbf{0.516} & \textbf{0.510} & \textbf{0.571} \\
\bottomrule
\end{tabular}
\caption{Node deletion. Bold and underlining mark the two post-hoc AUCs closest to 0.5, in that order.}
\label{tab:forgetting_node}
\end{table*}

\subsubsection{Evaluation Protocol.}
We evaluate from two perspectives: \textbf{utility preservation} and \textbf{forgetting effectiveness}.
\begin{itemize}[leftmargin=*]
    \item \textbf{Utility Preservation.} We adopt $C$-way 1-shot node classification under a fixed downstream split, reporting mean accuracy and standard deviation over 20 runs. We compare the original (\textbf{Ori}), retrained (\textbf{Retrain}), and unlearned (\textbf{\modelname}) models. An ideal method should stay close to Ori while approaching the same-granularity Retrain.
    \item \textbf{Forgetting Effectiveness.} Under a unified probe construction and attack protocol, we employ two complementary attacks, membership inference attack (\textbf{MIA}, edge-level) and unlearning inversion attack (\textbf{UIA}, node-level). Both are compared across the Ori / Retrain / \modelname~states, using attack AUC as the primary metric. The more thorough the forgetting, the closer the unlearned model's attack performance should be to Retrain.
\end{itemize}

\subsection{\textit{RQ1:} Utility Preservation after Unlearning}
\label{sec:exp_utility}
Results (Table~\ref{tab:RQ1_1}) demonstrate that:
\ding{182} Across 7 datasets and 3 deletion granularities, \modelname~achieves the smallest average gap to the same-granularity Retrain among utility-reporting methods (1.38 pp), indicating that it preserves downstream representations while removing the requested data.
\ding{183} \modelname~ranks among the top two utility-preserving methods in 18 of the 21 target--granularity cases (85.7\%). Moreover, it remains within the top two under all three deletion granularities on five of the seven targets, demonstrating consistently strong utility preservation across datasets and deletion requests.
\ding{184} On cross-domain targets affected by cross-domain negative sampling (Home, Wiki, arXiv), \modelname~has a lower average gap than Gradient Ascent, ScaleGUN, and MEGU, suggesting that the framework helps preserve representations of retained nodes across domains.

\subsection{\textit{RQ2:} Forgetting Effectiveness}
\label{sec:exp_forgetting}
We evaluate forgetting with edge-level MIA and node-level UIA under node deletion, using Retrain as the standard reference.
Results (Table~\ref{tab:forgetting_node}) demonstrate that:
\ding{182} Under node deletion, \modelname~achieves the smallest mean absolute gap to \textbf{Retrain} on both MIA (0.0049) and UIA (0.0043), and ranks closest to random guessing on \textbf{6}/7 targets for each attack. For example, on CiteSeer, \modelname~obtains 0.513 UIA, nearly identical to Retrain at 0.515.
\ding{183} Heuristic baselines often fail to suppress residual leakage. On \texttt{PubMed} MIA, \modelname~reaches 0.518, close to Retrain, whereas \texttt{Gradient Ascent} and \texttt{GNNDelete} remain at 0.725 and 0.695, close to Ori (0.722).
\ding{184} \texttt{ScaleGUN} and \texttt{MEGU} are close to Retrain on a few entries but inconsistent across MIA/UIA blocks, whereas \modelname~stays closest or near-closest across both attacks.
\ding{185} MIA and UIA are complementary: some baselines pass one attack but fail the other (\eg, \texttt{MEGU}: 0.548 MIA on Cora but 0.679 UIA on PubMed), whereas \modelname~differs from Retrain by at most 0.004 AUC for both attacks on each of the three cross-domain targets.

\begin{figure}[t]
\centering
\includegraphics[width=\linewidth]{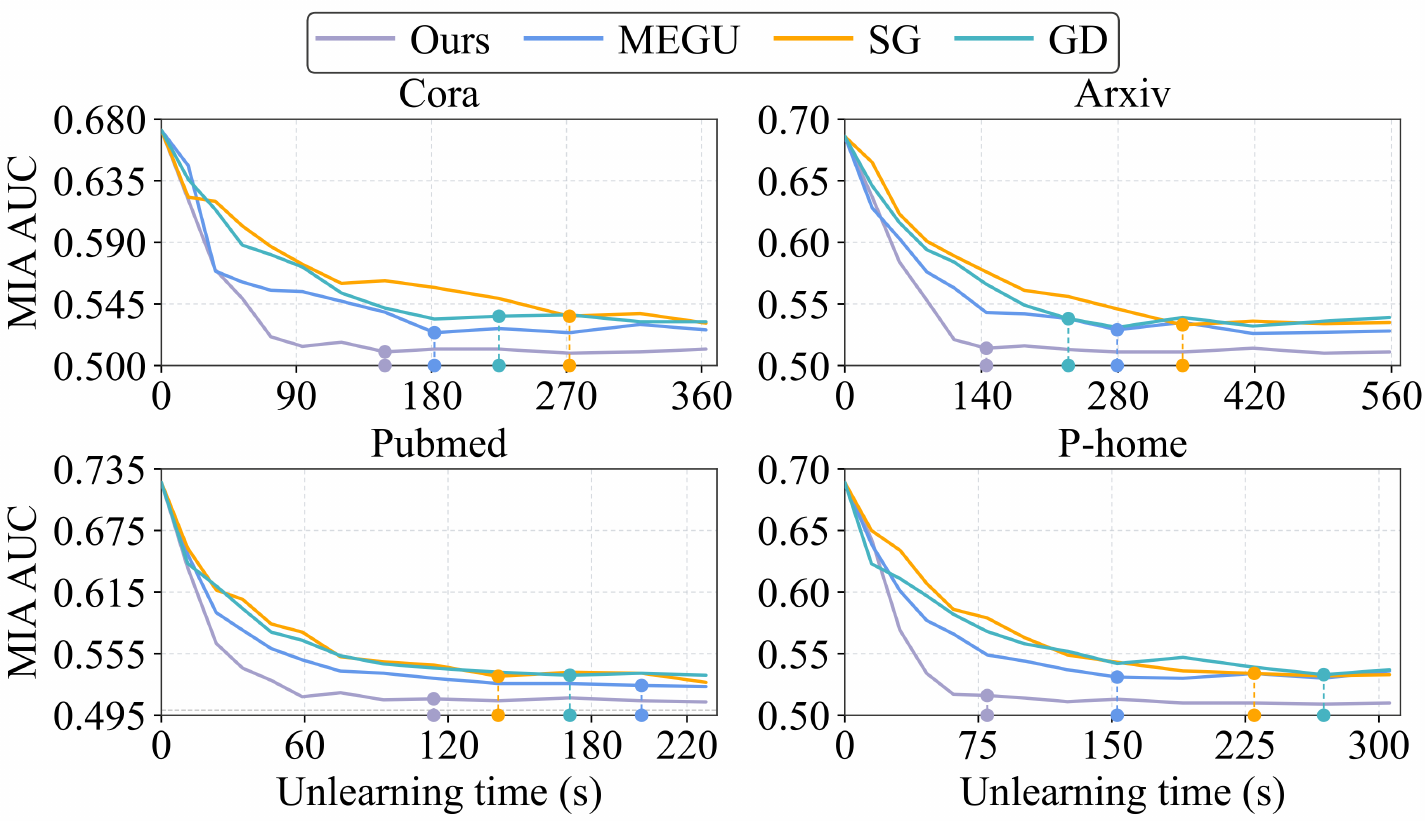}
\caption{MIA AUC vs.\ unlearning time on four datasets.
\modelname~reaches retrain-comparable forgetting fastest.}
\label{fig:efficiency}
\end{figure}

\subsection{\textit{RQ3:} Unlearning Efficiency}
\label{sec:exp_efficiency}
Unlike RQ1, which evaluates downstream utility, we measure the wall-clock time until MIA AUC reaches a stable plateau.
Results (Figure~\ref{fig:efficiency}) demonstrate that:
\ding{182} Across all four datasets, \modelname~reaches the retrain-comparable MIA plateau first, requiring only about 50\% of the time of the fastest competing baseline in the best case.
\ding{183} On \texttt{ogbn-arXiv}, the largest graph, \modelname~reaches the plateau in about 145 seconds versus roughly 230 seconds for the earliest competitor.
\ding{184} This faster time to effective forgetting is consistent with  Parametric Information Bottleneck, which restricts updates to local low-rank adapters while freezing the shared backbone.

\begin{figure}[t]
\centering
\includegraphics[width=\linewidth]{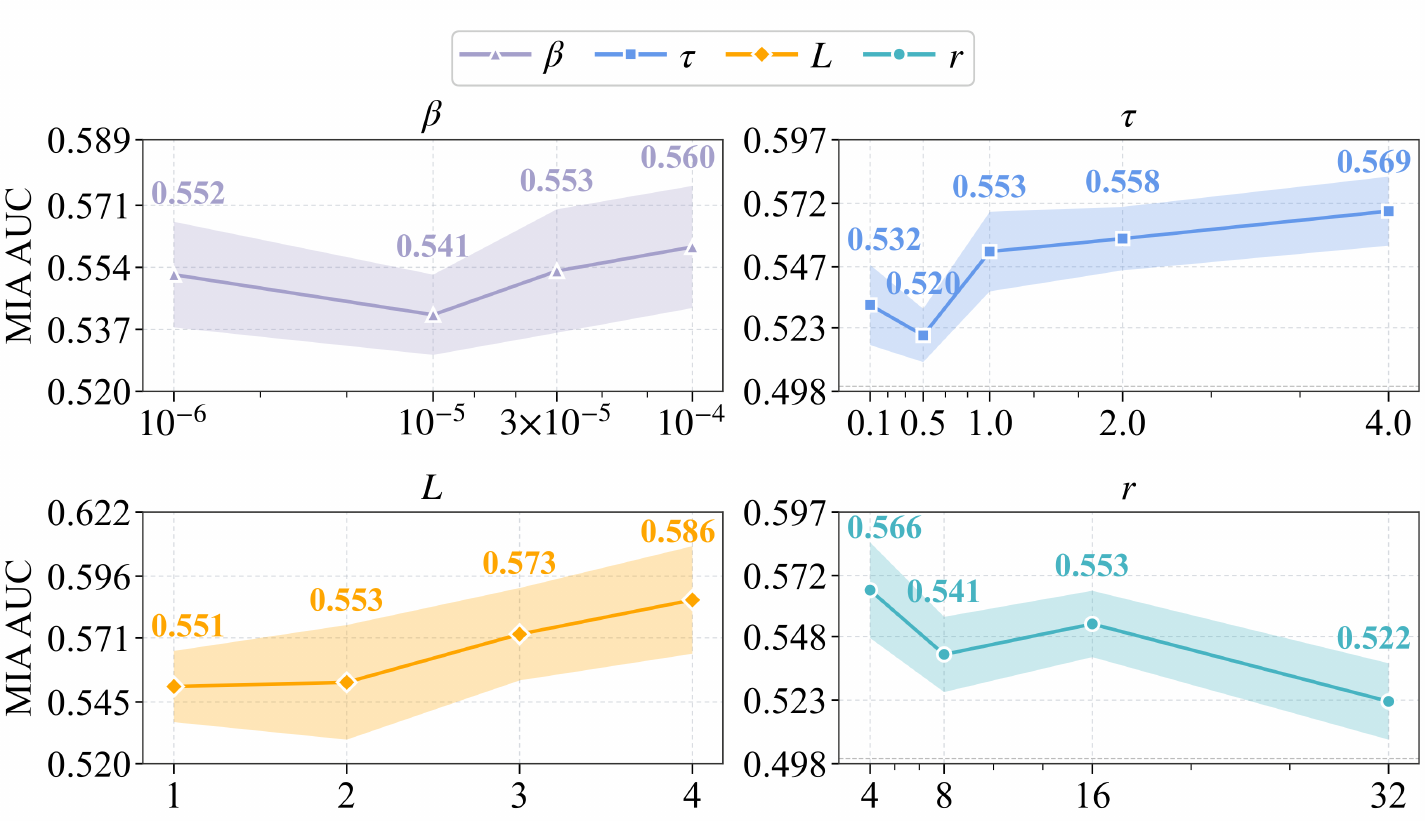}
\caption{Sensitivity to $\beta$, $\tau$, $L$, and $r$ on Cora. MIA AUC varies smoothly within $\sim$0.05 across all settings.}
\label{fig:hyper}
\end{figure}

\subsection{\textit{RQ4:} Hyperparameter Sensitivity}
\label{sec:exp_hyperparam}
We analyze four key hyperparameters on \texttt{Cora} under node deletion: trade-off coefficient $\beta$, contrastive temperature $\tau$, anchoring hops $L$, and adapter rank $r$.
Results (Figure~\ref{fig:hyper}) demonstrate that:
\ding{182} Across the tested ranges, the MIA AUC spans only 0.019, 0.049, 0.035, and 0.044 when varying $\beta$, $\tau$, $L$, and $r$, respectively, indicating limited sensitivity to hyperparameter choices.
\ding{183} The $\beta$ curve remains stable within 0.541--0.560. For $\tau$, the lowest AUC is obtained at $\tau{=}0.5$ (0.520), followed by a gradual increase at larger values, suggesting that a moderate contrastive temperature is preferable.
\ding{184} Increasing $L$ from 1 to 4 raises the MIA AUC from 0.551 to 0.586, indicating that a compact anchoring neighborhood better preserves forgetting effectiveness.

\begin{figure}[t]
\centering
\includegraphics[width=\linewidth]{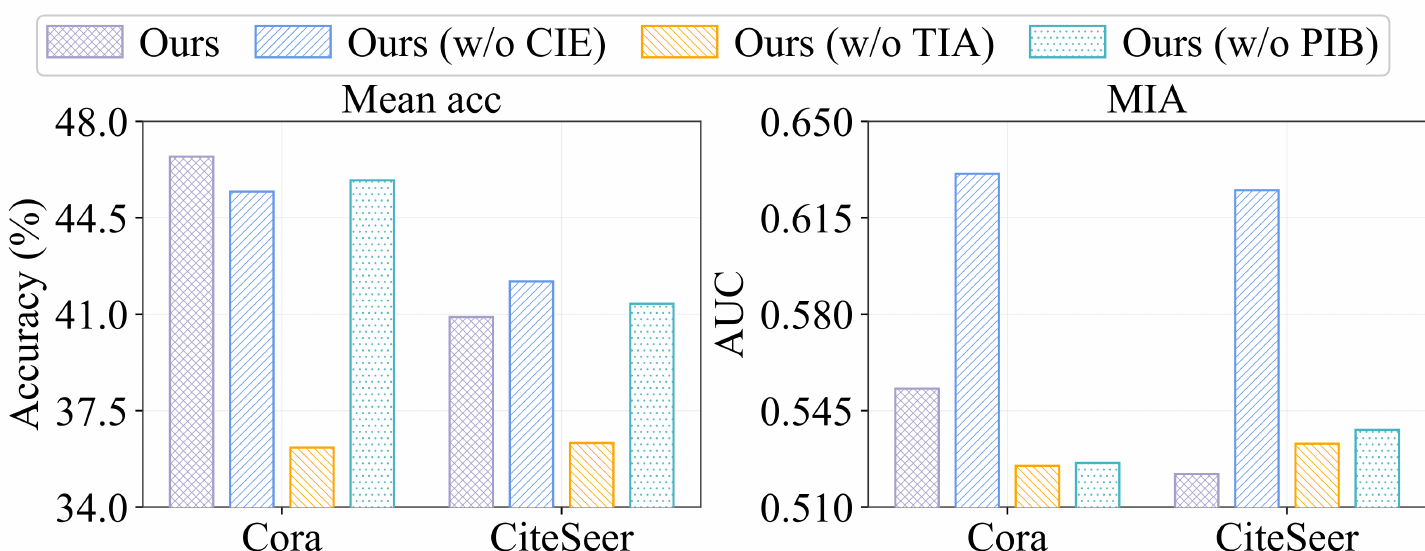}
\caption{Ablation under node deletion on Cora and CiteSeer. We remove CIE, TIA, or PIB one at a time.}
\label{fig:ablation}
\end{figure}

\subsection{\textit{RQ5:} Ablation Study}
\label{sec:exp_ablation}
We assess each component of \modelname~by removing one module at a time:
\begin{itemize}[leftmargin=*]
    \item \textbf{\modelname~(\textit{w/o} CIE):} omits Contrastive Information Erasure (Section~\ref{sec:cie}) from the unlearning objective.
    \item \textbf{\modelname~(\textit{w/o} TIA):} omits Topology Information Anchoring (Section~\ref{sec:tia}) from the unlearning objective.
    \item \textbf{\modelname~(\textit{w/o} PIB):} removes the Parametric Information Bottleneck (Section~\ref{sec:pib}), lifting the restriction on which parameters can change during unlearning.
\end{itemize}
Results (Figure~\ref{fig:ablation}) show distinct roles:
\ding{182} Removing CIE most clearly degrades forgetting: MIA AUC increases from 0.553 to 0.631 on \texttt{Cora} and from 0.522 to 0.625 on \texttt{CiteSeer}, confirming that CIE is essential for erasing deleted information.
\ding{183} Removing TIA causes the largest utility drop (\eg, 46.7\% $\rightarrow$ 36.2\% on \texttt{Cora}), validating that subgraph anchoring prevents disruption of the shared GFM representation space.
\ding{184} Removing PIB produces a mixed utility--forgetting trade-off: downstream accuracy changes inconsistently across datasets, and MIA does not improve uniformly. This suggests that PIB primarily constrains the update scope and improves parameter efficiency.
\ding{185} Overall, the results support the distinct roles of CIE in forgetting, TIA in utility preservation, and PIB in parameter-efficient update control.
\section{Conclusion}
\label{sec:conclusion}
In this work, we propose \modelname, a graph foundation model framework with unlearning capability.
Through the coordination of its components, \modelname~removes the information of target data while preserving cross-domain generalization.
Extensive experiments show that \modelname~achieves strong forgetting effectiveness under MIA and UIA attack scenarios, preserves retrain-level downstream utility, and converges faster than existing graph unlearning baselines.
Overall, \modelname~offers a promising step toward privacy-compliant graph foundation models.

\section*{Acknowledgments}
This work was supported by the National Natural Science Foundation of China (NSFC) under Grants No. 623B2010, U2541212, and 62672017.

\bibliography{main}

\clearpage
\appendix
\counterwithin{table}{section}
\counterwithin{figure}{section}
\counterwithin{equation}{section}

\section{Notations}
\label{sec:notations}
Unless conventional notation suggests otherwise, scalars are denoted by thin letters, vectors by boldface lowercase letters, matrices by boldface uppercase letters, and sets by calligraphic fonts.
Commonly used symbols are summarized in Table~\ref{tab:notation}.
Symbols that are specific to an algorithmic variant or a proof are introduced where they first appear.

\begin{table}[H]
\centering
\footnotesize
\setlength{\tabcolsep}{3pt}
\renewcommand{\arraystretch}{0.94}
\begin{tabular}{@{}l >{\raggedright\arraybackslash}p{0.62\linewidth}@{}}
\toprule
\textbf{Notation} & \textbf{Description} \\
\midrule
$G=(\mathcal{V},\mathcal{E})$ & Graph with node set and edge set. \\
$\mathbf{A},\mathbf{X},\mathbf{Z}$ & Adjacency, features, and representations. \\
$\mathbf{h}_v,\mathbf{z}_v$ & Shared-GCN embedding and adapter-corrected representation of node $v$. \\
$d_{\mathrm{in}},d$ & Unified projected input dimension and representation dimension. \\
$K,\ k,\ \mathcal{V}_k$ & Number, index, and node set of source domains. \\
$\mathcal{V}=\bigsqcup_{k=1}^{K}\mathcal{V}_k,\ N$ & Global node set of the block-diagonal multi-domain graph and its cardinality $N=|\mathcal{V}|$. \\
$D_f,\ D_r$ & Forgetting data set and retained data set. \\
$v_d$ & Deleted node in node-level unlearning. \\
$\boldsymbol{\theta}^{\star}$ & Frozen shared GCN parameters after pre-training. \\
$p_k,\ \Delta_k$ & Domain prompt and low-rank adapter of domain $k$. \\
$\boldsymbol{\Theta},\ \boldsymbol{\Theta}'$ & Pre-trained and unlearned model parameters. \\
$\mathcal{F}(v_d)$ & Contrastive footprint of $v_d$ from pre-training. \\
$\mathcal{F}^{+},\mathcal{F}^{-},\mathcal{F}^{-}_{\mathrm{cross}}$ & Positive, intra-domain negative, and cross-domain negative footprint sets. \\
$\mathcal{N}_L(v_d)$ & $L$-hop neighborhood used by TIA. \\
$\mathcal{A}(v_d)$ & Affected node set for unlearning update. \\
$d(u),\ \widetilde{d}(u)$ & Representation drift and its normalized weight. \\
$I_{\mathrm{vCLUB}}$ & Contrastive surrogate of $I(\mathbf{Z};D_f)$. \\
$\mathcal{L}_{\mathrm{f}},\mathcal{L}_{\mathrm{retain}},\mathcal{J}$ & CIE loss, TIA loss, and overall objective. \\
$\beta,\tau,L,r$ & Retention trade-off, shared contrastive temperature for pre-training and CIE, TIA hop range, and adapter rank. \\
$\lambda_{\mathrm{cross}},\lambda_{\mathrm{topo}}$ & Cross-domain CIE and topology anchoring weights. \\
$L_{\mathrm{g}}$ & GNN depth; $L$ is reserved for TIA hops. \\
\bottomrule
\end{tabular}
\caption{Commonly used notations.}
\label{tab:notation}
\end{table}

\section{Algorithms and Complexity Analysis}
\label{sec:alg}

\modelname~has three stages. Multi-domain contrastive \emph{pre-training} learns the shared GCN, domain prompts, and low-rank adapters. Few-shot \emph{fine-tuning} trains a downstream prompt with the pre-trained model frozen. Post-hoc \emph{unlearning} updates only the adapters in the affected domains.
The first two stages follow standard contrastive pre-training and downstream fine-tuning recipes. We describe them here for completeness and reproducibility.
The third stage, by contrast, directly instantiates the objectives in Section~\ref{sec:framework} (Eqs.~\eqref{eq:rep_uib}, \eqref{eq:forget}, \eqref{eq:retain_loss}, and~\eqref{eq:adapter_update}). Algorithm~\ref{alg:unlearn} details the procedure for deleting a node from a source graph.

\subsection{Multi-Domain Contrastive Pre-training}
\label{sec:alg_pretrain}

We jointly optimize the shared GCN, the domain prompts $\{p_k\}$, and the low-rank adapters $\{\Delta_k\}$ across $K$ source domains.
For the block-diagonal multi-domain graph, we write $\mathcal{V}:=\bigsqcup_{k=1}^{K}\mathcal{V}_k$ and $N:=|\mathcal{V}|=\sum_{k=1}^{K}|\mathcal{V}_k|$.
After projection to a common $d_{\mathrm{in}}$-dimensional space, node features pass through the domain prompt and the shared $L_{\mathrm{g}}$-layer GCN. For $v\in\mathcal{V}_k$, the adapter yields $\mathbf{z}_v=\operatorname{ELU}(\mathbf{h}_v+\Delta_k(\mathbf{h}_v))$.
The resulting parameters are $\boldsymbol{\Theta}=(\boldsymbol{\theta}^{\star},\{p_k\},\{\Delta_k\})$.
For each anchor $v$, we store one positive neighbor in $\mathcal{F}^{+}(v)$ and $M$ non-neighbors split into intra-domain negatives $\mathcal{F}^{-}(v)$ and cross-domain negatives $\mathcal{F}^{-}_{\mathrm{cross}}(v)$. Let $s_{vu}=\cos(\mathbf{z}_v,\mathbf{z}_u)$. Averaging Eq.~\eqref{eq:pretrain_nce} over the source nodes gives the pre-training objective
\begin{equation}
\mathcal{L}_{\mathrm{pre}}=
-\frac{1}{N}\sum_{v\in\mathcal{V}}
\log\frac{\sum_{u\in\mathcal{F}^{+}(v)}\exp(s_{vu}/\tau)}
{\sum_{u\in\mathcal{F}^{-}(v)}\exp(s_{vu}/\tau)}.
\label{eq:pretrain_infonce}
\end{equation}
The denominator uses only intra-domain negatives and requires $|\mathcal{F}^{-}(v)|\ge 1$. The footprint registry retains both negative sets, with $|\mathcal{F}^{-}(v)|+|\mathcal{F}^{-}_{\mathrm{cross}}(v)|=M$.
For node deletion, CIE reverses the intra-domain loss at the same temperature $\tau$ and handles cross-domain negatives separately in the second term of Eq.~\eqref{eq:forget}.
Algorithm~\ref{alg:pretrain} summarizes how we train the model and store the sampled pairs.

\begin{algorithm}[t]
\caption{Multi-domain pre-training of \modelname.}
\label{alg:pretrain}
\textbf{Input:} Source-domain graphs $\{G_k=(\mathbf{X}_k,\mathbf{A}_k)\}_{k=1}^{K}$; unified input dimension $d_{\mathrm{in}}$; representation dimension $d$; adapter rank $r$; number of negatives $M$; temperature $\tau$; GCN depth $L_{\mathrm{g}}$; $E$ epochs of pre-training.\\
\textbf{Output:} Full pre-trained model $\boldsymbol{\Theta}=(\boldsymbol{\theta}^{\star},\{p_k\},\{\Delta_k\})$ and the contrastive footprint registry.
\begin{algorithmic}[1]
\STATE Project each feature matrix $\mathbf{X}_k$ onto a shared $d_{\mathrm{in}}$-dimensional input space using domain-specific PCA;
\STATE Form the block-diagonal graph. For each anchor $v$, register one positive neighbor in $\mathcal{F}^{+}(v)$ and split $M$ sampled non-neighbors into $\mathcal{F}^{-}(v)$ and $\mathcal{F}^{-}_{\mathrm{cross}}(v)$ according to their source domains;
\STATE Initialize the shared GCN, domain prompts $\{p_k\}$, and low-rank adapters $\{\Delta_k\}$ for joint training;
\FOR{epoch $=1,\ldots,E$}
    \FOR{each domain $k=1,\ldots,K$}
        \STATE Modulate features by the domain prompt: $\tilde{\mathbf{X}}_k\gets p_k(\mathbf{X}_k)$;
        \STATE Encode with the shared GCN: $\mathbf{H}_k\gets\mathrm{GCN}(\tilde{\mathbf{X}}_k,\mathbf{A}_k)$;
        \STATE Adapter-corrected representation: $\mathbf{Z}_k\gets\operatorname{ELU}\!\left(\mathbf{H}_k+\Delta_k(\mathbf{H}_k)\right)$;
    \ENDFOR
    \STATE Compute $\mathcal{L}_{\mathrm{pre}}$ by Eq.~\eqref{eq:pretrain_infonce} using only intra-domain negatives in each denominator;
    \STATE Minimize $\mathcal{L}_{\mathrm{pre}}$ by jointly updating the shared GCN, domain prompts, and low-rank adapters;
\ENDFOR
\STATE Early-stop on $\mathcal{L}_{\mathrm{pre}}$ and save $\boldsymbol{\Theta}=(\boldsymbol{\theta}^{\star},\{p_k\},\{\Delta_k\})$.
\end{algorithmic}
\end{algorithm}

\subsection{Few-Shot Downstream Fine-tuning}
\label{sec:alg_finetune}

Fine-tuning first maps the target features to the same $d_{\mathrm{in}}$-dimensional input space used during pre-training and keeps the entire pre-trained model $\boldsymbol{\Theta}$ frozen. It adapts to a $C$-way $S$-shot target task, where $C$ is the number of classes and $S$ is the number of labeled support nodes per class, through a lightweight downstream prompt $\phi$ acting on the projected input features.
Because a held-out target has no domain-specific adapter of its own, we assign equal weight to each frozen source adapter,
\begin{equation}
\begin{aligned}
\bar{\Delta}(\mathbf{H}_t)
&=\frac{1}{K}\sum_{k=1}^{K}\Delta_k(\mathbf{H}_t),\\
\mathbf{H}_t
&=\operatorname{GCN}_{\boldsymbol{\theta}^{\star}}
\big(\phi(\mathbf{X}_t),\mathbf{A}_t\big),\\
\hat{\mathbf{Z}}
&=\operatorname{ELU}\!\left(
\mathbf{H}_t+\bar{\Delta}(\mathbf{H}_t)
\right).
\end{aligned}
\label{eq:target_adapter_aggregation}
\end{equation}
This parameter-free aggregation provides a single deterministic adapter for both cross-dataset and cross-domain targets. Before unlearning, we average the source adapters learned during pre-training. After unlearning, we apply the same rule with the updated adapters for affected domains and the original adapters for all other domains. Neither case requires training an adapter on the target graph. For each class $c$ with support set $\mathcal{S}_c$, we compute the prototype $\boldsymbol{\mu}_c$ by averaging the resulting embeddings $\hat{\mathbf{z}}_v$ over its support nodes,
\begin{equation}
\boldsymbol{\mu}_c=\frac{1}{|\mathcal{S}_c|}\sum_{v\in\mathcal{S}_c}\hat{\mathbf{z}}_v,
\label{eq:prototype}
\end{equation}
and classify each node using a softmax over its cosine similarities to the class prototypes,
\begin{equation}
p(y{=}c\mid v)=
\frac{\exp\!\big(\cos(\hat{\mathbf{z}}_v,\boldsymbol{\mu}_c)\big)}
{\sum_{c'=1}^{C}\exp\!\big(\cos(\hat{\mathbf{z}}_v,\boldsymbol{\mu}_{c'})\big)}.
\label{eq:proto_softmax}
\end{equation}
Only $\phi$ is optimized, by minimizing the cross-entropy between $p(y\mid v)$ and the support labels. Predictions on the query set are obtained by $\arg\max_c p(y{=}c\mid v)$.
Algorithm~\ref{alg:finetune} summarizes the pipeline.

\begin{algorithm}[t]
\caption{Few-shot fine-tuning of \modelname.}
\label{alg:finetune}
\textbf{Input:} Frozen pre-trained model $\boldsymbol{\Theta}=(\boldsymbol{\theta}^{\star},\{p_k\},\{\Delta_k\})$; target graph $G_t=(\mathbf{X}_t,\mathbf{A}_t)$; $C$-way $S$-shot support set $\mathcal{S}=\bigcup_{c}\mathcal{S}_c$ with labels; query set $\mathcal{Q}$; steps $T$.\\
\textbf{Output:} Predicted labels $\{\hat{y}_v\}_{v\in\mathcal{Q}}$.
\begin{algorithmic}[1]
\STATE Project $\mathbf{X}_t$ onto the shared $d_{\mathrm{in}}$-dimensional input space via a target-specific PCA projection;
\STATE Initialize a lightweight downstream prompt $\phi$ and form the frozen source-adapter aggregate $\bar{\Delta}(\mathbf{H})=\frac{1}{K}\sum_{k=1}^{K}\Delta_k(\mathbf{H})$; keep $\boldsymbol{\Theta}$ frozen;
\FOR{step $=1,\ldots,T$}
    \STATE Encode the prompted input: $\mathbf{H}_t\gets\mathrm{GCN}_{\boldsymbol{\theta}^{\star}}(\phi(\mathbf{X}_t),\mathbf{A}_t)$;
    \STATE Apply the aggregated source adapters: $\hat{\mathbf{Z}}\gets\operatorname{ELU}\!\left(\mathbf{H}_t+\bar{\Delta}(\mathbf{H}_t)\right)$;
    \STATE Use Eq.~\eqref{eq:prototype} to compute each class prototype from the labeled support examples;
    \STATE Apply the cosine-softmax classifier in Eq.~\eqref{eq:proto_softmax} to each support node;
    \STATE Update $\phi$ by the cross-entropy loss on $\mathcal{S}$;
\ENDFOR
\STATE Recompute prototypes and assign $\hat{y}_v\gets\arg\max_{c}\,p(y{=}c\mid v)$ for every $v\in\mathcal{Q}$.
\end{algorithmic}
\end{algorithm}

\subsection{Representation-Level Unlearning}
\label{sec:alg_unlearn}

Unlearning operates with the shared GCN $\boldsymbol{\theta}^{\star}$ and domain prompts $\{p_k\}$ frozen, updating only the affected-domain adapters and realizing the objective in Eq.~\eqref{eq:rep_uib} through CIE, TIA, and PIB.
For node deletion, $D_f=\{v_d\}$. \modelname~reads its footprint $\mathcal{F}(v_d)$ from the registry, gathers $\mathcal{N}_L(v_d)$, and estimates drift and anchoring targets from frozen forward passes over the affected receptive fields of $G$ and $G\setminus v_d$.
During optimization, the trainable representation $\mathbf{z}_{v_d}$ required by CIE and the trainable representations $\{\mathbf{z}_u:u\in\mathcal{A}(v_d)\}$ are computed on the original graph $G$. In contrast, TIA uses the precomputed representations on $G\setminus v_d$ as frozen post-deletion targets $\{\mathbf{z}_u^{\mathrm{sub}}:u\in\mathcal{A}(v_d)\}$. Thus, although $v_d\notin\mathcal{A}(v_d)$ and is never used as a retention anchor, its representation is explicitly available for every similarity term in Eq.~\eqref{eq:forget}.
It then minimizes the CIE loss (Eq.~\eqref{eq:forget}) and the TIA loss (Eq.~\eqref{eq:retain_loss}) jointly, updating only the low-rank adapters of the involved domains (Eq.~\eqref{eq:adapter_update}).
Algorithm~\ref{alg:unlearn} summarizes the node-level pipeline. Edge and node-feature deletion follow the same unlearning objective with granularity-specific construction of $D_f$, the affected set, and the anchoring target, as detailed below.

\begin{algorithm}[t]
\caption{Node-level unlearning pipeline of \modelname.}
\label{alg:unlearn}
\textbf{Input:} Frozen shared GCN $\boldsymbol{\theta}^{\star}$, frozen domain prompts $\{p_k\}$, adapters $\{\Delta_k\}$, graph $G$, deleted node $v_d$, hyperparameters $\beta,\tau,\lambda_{\mathrm{cross}},\lambda_{\mathrm{topo}},L,r,\eta$; number of unlearning steps $T$.\\
\textbf{Output:} Unlearned model $\boldsymbol{\Theta}'=(\boldsymbol{\theta}^{\star},\{p_k\},\{\Delta'_k\})$ with updated adapters on affected domains.
\begin{algorithmic}[1]
\STATE Set $D_f=\{v_d\}$; identify the contrastive footprint $\mathcal{F}(v_d)$ and the local neighborhood $\mathcal{N}_L(v_d)$;
\STATE Build affected set $\mathcal{A}(v_d)=\mathcal{F}(v_d)\cup(\mathcal{N}_L(v_d)\setminus\mathcal{F}(v_d))$;
\STATE For every retained node $u\in\mathcal{A}(v_d)$, compute drift scores $d(u)$ and normalized weights $\widetilde{d}(u)$ from frozen forward passes on $G$ and $G\setminus v_d$, and take the latter representations as the frozen targets $\mathbf{z}_u^{\mathrm{sub}}$;
\FOR{each unlearning step $t=1,\ldots,T$}
    \STATE On the original graph $G$, compute $\mathbf{z}_{v_d}$ and $\mathbf{z}_u$ for every $u\in\mathcal{A}(v_d)$ using the trainable adapters;
    \STATE Compute CIE loss $\mathcal{L}_{\mathrm{f}}$ by Eq.~\eqref{eq:forget};
    \STATE Compute TIA loss $\mathcal{L}_{\mathrm{retain}}$ by Eq.~\eqref{eq:retain_loss};
    \STATE $\mathcal{J}\gets \mathcal{L}_{\mathrm{f}}+\beta\mathcal{L}_{\mathrm{retain}}$;
    \STATE Update only adapters on affected domains by Eq.~\eqref{eq:adapter_update};
\ENDFOR
\end{algorithmic}
\end{algorithm}

\paragraph{Edge-level unlearning.}
For an edge deletion $e_d=(u,v)$ within a single domain, the request removes the edge rather than a node.
We define the forgetting set as $D_f=\{e_d\}$ and always use both endpoints, $R(e_d)=\{u,v\}$, regardless of whether either endpoint selected the other as its positive during pre-training. This construction supports arbitrary source-edge requests and prevents the edge-level forgetting objective from becoming empty when the deleted edge is absent from the stored positive-pair registry.
CIE breaks the deleted endpoint association by averaging the losses for both directions of the edge and minimizing the result
\begin{equation*}
\mathcal{L}_{\mathrm{f}}^{\mathrm{edge}}
=\frac{1}{|R(e_d)|}\sum_{w\in R(e_d)}
\cos(\mathbf{z}_w,\mathbf{z}_{\bar{w}})
=\cos(\mathbf{z}_u,\mathbf{z}_v),
\end{equation*}
where $\bar{w}$ denotes the other endpoint. TIA anchors the affected set $\mathcal{A}(e_d)=\{u,v\}\cup\mathcal{N}_L(u)\cup\mathcal{N}_L(v)$ to targets read from a frozen forward pass on the edge-removed graph $G\setminus e_d$.
The full procedure is given in Algorithm~\ref{alg:unlearn_edge}.

\begin{algorithm}[t]
\caption{Edge-level unlearning of \modelname.}
\label{alg:unlearn_edge}
\textbf{Input:} Frozen shared GCN $\boldsymbol{\theta}^{\star}$, frozen domain prompts $\{p_k\}$, adapters $\{\Delta_k\}$, graph $G$, deleted edge $e_d=(u,v)$ within one domain, hyperparameters $\beta,\lambda_{\mathrm{topo}},L,r,\eta$; number $T$ of steps for each unlearning request.\\
\textbf{Output:} Unlearned model $\boldsymbol{\Theta}'=(\boldsymbol{\theta}^{\star},\{p_k\},\{\Delta'_k\})$ with updated adapters on the affected domain.
\begin{algorithmic}[1]
\STATE Remove $e_d$ to obtain the modified graph $G\setminus e_d$;
\STATE Set $D_f=\{e_d\}$ and $R(e_d)=\{u,v\}$; for $w\in R(e_d)$, let $\bar{w}$ denote the opposite endpoint;
\STATE On $G\setminus e_d$, form $\mathcal{A}(e_d)=\{u,v\}\cup\mathcal{N}_L(u)\cup\mathcal{N}_L(v)$ from the endpoints and their neighborhoods;
\STATE Compute anchoring targets $\mathbf{z}_w^{\mathrm{sub}}$ on $G\setminus e_d$ by running a forward pass with the model frozen;
\FOR{each unlearning step $t=1,\ldots,T$}
    \STATE For $w\in\mathcal{A}(e_d)$, compute $\mathbf{z}_w$ on $G\setminus e_d$ using the adapters for the corresponding domains;
    \STATE CIE: $\mathcal{L}_{\mathrm{f}}^{\mathrm{edge}}=\frac{1}{|R(e_d)|}\sum_{w\in R(e_d)}\cos(\mathbf{z}_w,\mathbf{z}_{\bar{w}})=\cos(\mathbf{z}_u,\mathbf{z}_v)$, breaking the association between the endpoints of the deleted edge;
    \STATE TIA: compute the granularity-specific $\mathcal{L}_{\mathrm{retain}}$ anchoring $\mathcal{A}(e_d)$ to the targets;
    \STATE $\mathcal{J}\gets\mathcal{L}_{\mathrm{f}}^{\mathrm{edge}}+\beta\mathcal{L}_{\mathrm{retain}}$; use Eq.~\eqref{eq:adapter_update} to update only the adapters of affected domains;
\ENDFOR
\end{algorithmic}
\end{algorithm}

\paragraph{Node-feature-level unlearning.}
For node-feature deletion, $D_f=\{\mathbf{X}_{v_d,:}\}$ and the topology is unchanged. The requested row is replaced by the domain feature mean, yielding a masked-feature graph $\tilde{G}$.
CIE reuses the reversed-contrastive loss on the footprint $\mathcal{F}(v_d)$ (Eq.~\eqref{eq:forget}), whereas the anchoring targets are recomputed by the \emph{frozen} model on $\tilde{G}$, so that TIA anchors each affected node to the representation it would take once the feature is masked.
Unlike node deletion, $v_d$ itself is retained and anchored.
Algorithm~\ref{alg:unlearn_feat} summarizes the pipeline.

\begin{algorithm}[t]
\caption{Node-feature-level unlearning of \modelname.}
\label{alg:unlearn_feat}
\textbf{Input:} Frozen shared GCN $\boldsymbol{\theta}^{\star}$, frozen domain prompts $\{p_k\}$, adapters $\{\Delta_k\}$, graph $G$, node $v_d$ whose features are deleted, hyperparameters $\beta,\tau,\lambda_{\mathrm{cross}},\lambda_{\mathrm{topo}},L,r,\eta$; number $T$ of steps for each unlearning request.\\
\textbf{Output:} Unlearned model $\boldsymbol{\Theta}'=(\boldsymbol{\theta}^{\star},\{p_k\},\{\Delta'_k\})$ with updated adapters on affected domains.
\begin{algorithmic}[1]
\STATE Replace the feature row of $v_d$ by the domain feature mean (a mask value more stable than a zero vector), forming the masked-feature graph $\tilde{G}$ (topology unchanged);
\STATE Set $D_f=\{\mathbf{X}_{v_d,:}\}$; retrieve the stored contrastive footprint $\mathcal{F}(v_d)$ from the registry;
\STATE Build affected set $\mathcal{A}(v_d)=\{v_d\}\cup\mathcal{F}(v_d)\cup(\mathcal{N}_L(v_d)\setminus\mathcal{F}(v_d))$, with $v_d$ explicitly retained as an anchor;
\STATE Compute anchoring targets $\mathbf{z}_u^{\mathrm{sub}}$ via a frozen forward pass on $\tilde{G}$ through the frozen shared GCN, domain prompts, and pre-unlearning adapters, followed by ELU;
\FOR{each unlearning step $t=1,\ldots,T$}
    \STATE For $u\in\mathcal{A}(v_d)$, compute $\mathbf{z}_u$ on $\tilde{G}$ using the adapters for the corresponding domains;
    \STATE CIE: use Eq.~\eqref{eq:forget} to compute the reversed-contrastive loss $\mathcal{L}_{\mathrm{f}}$ over the stored footprint $\mathcal{F}(v_d)$;
    \STATE TIA: compute the granularity-specific $\mathcal{L}_{\mathrm{retain}}$ using $\{\mathbf{z}_u^{\mathrm{sub}}\}$ as anchors for the nodes in $\mathcal{A}(v_d)$;
    \STATE $\mathcal{J}\gets\mathcal{L}_{\mathrm{f}}+\beta\mathcal{L}_{\mathrm{retain}}$; use Eq.~\eqref{eq:adapter_update} to update only the adapters of affected domains;
\ENDFOR
\end{algorithmic}
\end{algorithm}

\subsection{Computational Complexity}
\label{sec:appendix_complexity}

We analyze the three stages of \modelname.
Let $f$ be an $L_{\mathrm{g}}$-layer GNN with hidden dimension $d$ and adapter rank $r\ll d$, where $L$ is reserved for the TIA anchoring hop range in $\mathcal{N}_L(\cdot)$. For a graph we write $N=|\mathcal{V}|$ for the number of nodes and $|\mathcal{E}|$ for the number of edges.

\subsubsection{Pre-training.}
Each epoch costs $\mathcal{O}(L_{\mathrm{g}}|\mathcal{E}|d+L_{\mathrm{g}}Nd^2)$ for the shared GCN and $\mathcal{O}(Ndr)$ for the low-rank adapters, including forward and backward passes.
For each anchor $v$, Eq.~\eqref{eq:pretrain_infonce} scores one positive and at most $M$ intra-domain negatives. This gives an upper bound of $\mathcal{O}(NMd)$ on the cost of evaluating the loss.
For fixed model dimensions and sampling budget, the cost grows linearly with the number of nodes and edges.

\subsubsection{Fine-tuning.}
Fine-tuning freezes the entire pre-trained model and trains only the lightweight downstream prompt $\phi$.
Because $\phi$ acts on the input features, each of the $T$ steps re-encodes the graph with one frozen GCN forward pass at $\mathcal{O}(L_{\mathrm{g}}|\mathcal{E}|d+L_{\mathrm{g}}Nd^2)$, then rebuilds the prototypes and the cosine-softmax classifier over the $C$-way $S$-shot support and the query set at $\mathcal{O}\big((CS+|\mathcal{Q}|)Cd\big)$. Backpropagating to the input prompt through the GCN has the same asymptotic cost as the GCN forward pass.
Gradients also pass through the frozen source adapters, but only the downstream prompt $\phi$ receives parameter updates.

\subsubsection{Unlearning.}
Let the affected computation subgraphs contain $n_{\mathrm{aff}}$ nodes and $m_{\mathrm{aff}}$ edges, and let $K_{\mathrm{aff}}$ be the number of adapters implicated by the deletion request. For node and node-feature deletion, these are the domains represented in the contrastive footprint; for a within-domain edge deletion, $K_{\mathrm{aff}}=1$ for the domain containing the deleted endpoints. Two frozen forward passes on the corresponding subgraphs of $G$ and $G\setminus v_d$ produce drift scores, targets, and cacheable shared-encoder outputs. Ignoring their constant factor of two and the lower-order frozen-adapter evaluation during preparation, the preparation and per-step costs are
\begin{equation}
\begin{aligned}
C_{\mathrm{prep}}&=\mathcal{O}\!\left(L_{\mathrm{g}}m_{\mathrm{aff}}d+L_{\mathrm{g}}n_{\mathrm{aff}}d^2\right),\\
C_{\mathrm{step}}&=\mathcal{O}\!\left((|\mathcal{A}(v_d)|+K_{\mathrm{aff}})dr+(|\mathcal{A}(v_d)|+|\mathcal{F}(v_d)|)d\right).
\end{aligned}
\end{equation}
The $d^2$ term in $C_{\mathrm{prep}}$ accounts for GCN linear transformations; freezing removes backbone gradients but not this forward cost. Because the GCN and prompts remain fixed, their cached outputs are reused and only the adapters and CIE/TIA losses are recomputed, giving total request cost $C_{\mathrm{prep}}+T C_{\mathrm{step}}$ and $\mathcal{O}(K_{\mathrm{aff}}dr)$ trainable parameters. For edge and feature deletion, the same formula applies to the affected nodes in each case.

Retraining costs $\mathcal{O}(T_{\mathrm{rt}}(L_{\mathrm{g}}|\mathcal{E}|d+L_{\mathrm{g}}Nd^2))$ and backpropagates through the full graph and backbone. Full-parameter post-hoc methods also optimize $\mathcal{O}(L_{\mathrm{g}}d^2)$ backbone parameters. Thus, \modelname~reduces backpropagation and trainable parameters through cached local adapter optimization, but its preparation cost still depends on backbone depth and width.

\section{Proofs}
\label{sec:proof}

This appendix proves the two theorems stated in Section~\ref{sec:cie}:
Theorem~\ref{thm:controlled} (\emph{Controlled surrogate}), which certifies that the differentiable surrogate $I_{\mathrm{vCLUB}}$ tracks the intractable $I(\mathbf{Z};D_f)$ either as an upper bound (case~A) or with a provably finite gap (case~B),
and Theorem~\ref{thm:comono} (\emph{Co-monotonicity}), which relates the partial derivatives of the unlearning loss $\mathcal{L}_{\mathrm{f}}$ and the surrogate $I_{\mathrm{vCLUB}}$ with respect to each shared similarity coordinate.
The same variational principle can be instantiated for other deletion granularities by redefining the deletion variable and its granularity-specific score. In this work, we provide the formal derivation for node-level deletion and evaluate the edge- and node-feature-level extensions empirically in Appendix~\ref{sec:additional_results}.

Throughout, all mutual information is defined over the post-unlearning representation $\mathbf{Z}$, and the deleted object is modeled as a random variable $V_{\mathrm{del}}$ with prior $\pi$. Consistent with the notations in Table~\ref{tab:notation} and Appendix~\ref{sec:alg_pretrain}, $\mathcal{V}=\bigsqcup_{k=1}^{K}\mathcal{V}_k$ denotes the global node set of the block-diagonal source graph and $N=|\mathcal{V}|=\sum_{k=1}^{K}|\mathcal{V}_k|$; we write $s_u=\cos(\mathbf{z}_{v_d},\mathbf{z}_u)$ for the cosine similarity between the deletion target $v_d$ and node $u$. The retention term $I(\mathbf{Z};D_r)$ requires no surrogate or bound: as argued in Section~\ref{sec:tia}, the information a representation carries is determined by the representation itself, so anchoring the representation (TIA) preserves the encoded information directly. We therefore focus on the forgetting term.

\subsection{Setup: The Fixed Contrastive Conditional}
\label{sec:proof_setup}

Since $I(\mathbf{Z};D_f)$ is intractable in high dimensions, we follow the CLUB framework~\citep{cheng2020club}. Writing $\mathbf{z}$ for a realization of the random representation $\mathbf{Z}$, we replace the true conditional $p(v_d\mid\mathbf{z})$ by a computable, differentiable variational conditional $q(v_d\mid\mathbf{z})$. Crucially, $q$ contains \emph{no} trainable network: it is a fixed softmax over cosine similarities. For every candidate node $v\in\mathcal{V}$,
\begin{equation}
\begin{aligned}
q(v\mid\mathbf{z})
&=\frac{\exp\!\big(\bar{s}_{\mathrm{con}}(v,\mathbf{z})/\tau\big)}{Z(\mathbf{z})},\\
Z(\mathbf{z})&=\sum_{v'\in\mathcal{V}}\exp\!\big(\bar{s}_{\mathrm{con}}(v',\mathbf{z})/\tau\big),
\end{aligned}
\label{eq:proof_q}
\end{equation}
where the \emph{contrastive score} is the gap between the average positive and average negative similarities within the contrastive footprint of node $v$,
\begin{equation}
\bar{s}_{\mathrm{con}}(v,\mathbf{z})=\bar{s}^{+}(v,\mathbf{z})-\bar{s}^{-}(v,\mathbf{z}),
\label{eq:proof_scon}
\end{equation}
\begin{equation}
\begin{aligned}
\bar{s}^{+}(v,\mathbf{z})&=\frac{1}{|\mathcal{F}^{+}(v)|}\sum_{u\in\mathcal{F}^{+}(v)}\cos(\mathbf{z}_u,\mathbf{z}_v),\\
\bar{s}^{-}(v,\mathbf{z})&=\frac{1}{|\mathcal{F}^{-}_{\mathrm{all}}(v)|}\sum_{u\in\mathcal{F}^{-}_{\mathrm{all}}(v)}\cos(\mathbf{z}_u,\mathbf{z}_v),
\end{aligned}
\label{eq:proof_savg}
\end{equation}
where $\mathcal{F}^{-}_{\mathrm{all}}(v):=\mathcal{F}^{-}(v)\cup\mathcal{F}^{-}_{\mathrm{cross}}(v)$ pools the negatives. Here $\mathcal{F}^{+}(v),\mathcal{F}^{-}(v),\mathcal{F}^{-}_{\mathrm{cross}}(v)$ are the positive, intra-domain-negative, and cross-domain-negative footprint sets registered during pre-training (Section~\ref{sec:cie}). For concreteness we adopt a uniform prior over this global candidate set, $\pi=\mathrm{Uniform}(\mathcal{V})$, i.e., $\pi(v)=1/N$. This choice is used below in the true posterior and hence in the value of the constant $\varepsilon(\tau)$. The same argument applies to any other fixed prior, yielding the same dichotomy with a correspondingly adjusted constant. Substituting $q$ into the CLUB estimator gives the surrogate $I_{\mathrm{vCLUB}}(\mathbf{Z};D_f)$ of Eq.~\eqref{eq:vclub}.

We invoke two known results from the CLUB framework~\citep{cheng2020club}, stated here as lemmas for reference. Both are cited, not re-proven. Here $x,y$ denote random variables and $\mathrm{KL}$ denotes Kullback-Leibler divergence.

\begin{Lemma}[CLUB upper bound, Theorem~3.2 of~\citealp{cheng2020club}]
\label{lem:club_ub}
Let $q_\theta(x,y):=q_\theta(y\mid x)\,p(x)$. If
$\mathrm{KL}\!\big(p(x,y)\,\|\,q_\theta(x,y)\big)\le \mathrm{KL}\!\big(p(x)p(y)\,\|\,q_\theta(x,y)\big)$,
then $I(x;y)\le I_{\mathrm{vCLUB}}(x;y)$. Equality holds when $x$ and $y$ are independent random variables.
\end{Lemma}

\begin{Lemma}[CLUB bounded error, Corollary~3.3 of~\citealp{cheng2020club}]
\label{lem:club_err}
Suppose $\mathbb{E}_{p(x)}\!\big[\mathrm{KL}\!\big(p(y\mid x)\,\|\,q_\theta(y\mid x)\big)\big]\le\varepsilon$. If the reverse of the premise of Lemma~\ref{lem:club_ub} holds, i.e.,
$\mathrm{KL}\!\big(p(x,y)\,\|\,q_\theta(x,y)\big)> \mathrm{KL}\!\big(p(x)p(y)\,\|\,q_\theta(x,y)\big)$,
then $\big|I(x;y)-I_{\mathrm{vCLUB}}(x;y)\big|<\varepsilon$ holds for this estimator.
\end{Lemma}

For any pair $(p,q_\theta)$, the premises of Lemmas~\ref{lem:club_ub} and~\ref{lem:club_err} are complementary, so exactly one of the two lemmas applies.

\subsection{Proof of Theorem~\ref{thm:controlled} (Controlled Surrogate)}
\label{sec:proof_thm1}

\noindent\textbf{Theorem~\ref{thm:controlled}} (Controlled surrogate)\textbf{.}
\emph{Let $\varepsilon(\tau)=\log N+4/\tau$. Then $I_{\mathrm{vCLUB}}(\mathbf{Z};D_f)$ satisfies at least one of}
\emph{(A) $I(\mathbf{Z};D_f)\le I_{\mathrm{vCLUB}}(\mathbf{Z};D_f)$, or}
\emph{(B) $\big|I(\mathbf{Z};D_f)-I_{\mathrm{vCLUB}}(\mathbf{Z};D_f)\big|<\varepsilon(\tau)$.}
This closed form is the explicit constant referenced by case (B) in the main text.

\begin{proof}
We instantiate the CLUB variables as $x\leftarrow\mathbf{Z}$ and $y\leftarrow V_{\mathrm{del}}$, with $q$ the fixed conditional in Eq.~\eqref{eq:proof_q}. By the exhaustiveness noted above, if the premise of Lemma~\ref{lem:club_ub} holds we are in case (A) and $I_{\mathrm{vCLUB}}$ is an upper bound. It therefore remains to treat the complementary case, in which Lemma~\ref{lem:club_err} applies. There it suffices to exhibit a finite $\varepsilon$ with $\mathbb{E}_{p(\mathbf{z})}\!\big[\mathrm{KL}(p(\cdot\mid\mathbf{z})\,\|\,q(\cdot\mid\mathbf{z}))\big]\le\varepsilon$, and we show that $\varepsilon=\varepsilon(\tau)=\log N+4/\tau$ satisfies this bound.

\paragraph{Step 1: True posterior via collisions.}
Writing $\mathbf{z}=\mathbf{z}_{V_{\mathrm{del}}}$, where $\mathbf{z}_v$ is the representation-set realization produced when node $v$ is deleted, define the \emph{collision set}
\begin{equation}
\begin{aligned}
\mathcal{C}(\mathbf{z})&=\{v\in\mathcal{V}:\mathbf{z}_v=\mathbf{z}\},\\
k(\mathbf{z})&=|\mathcal{C}(\mathbf{z})|\ge 1,
\end{aligned}
\label{eq:proof_collision}
\end{equation}
i.e., the deletion targets that induce the same representation-set realization (structurally and representationally near-identical nodes). Under the uniform prior, Bayes' rule gives the true posterior
\begin{equation}
p(V_{\mathrm{del}}=v\mid\mathbf{z})=\frac{\mathbf{1}[v\in\mathcal{C}(\mathbf{z})]}{k(\mathbf{z})}.
\label{eq:proof_posterior}
\end{equation}
where $\mathbf{1}[\cdot]$ is the indicator function.

\paragraph{Step 2: Expand the KL.}
Since $p(v\mid\mathbf{z})=0$ for $v\notin\mathcal{C}(\mathbf{z})$ and we adopt the convention $0\log 0=0$,
\begin{equation}
\begin{aligned}
\mathrm{KL}_{\mathbf{z}}
&:=\mathrm{KL}\!\big(p(\cdot\mid\mathbf{z})\,\|\,q(\cdot\mid\mathbf{z})\big)\\
&=\sum_{v\in\mathcal{C}(\mathbf{z})}\frac{1}{k(\mathbf{z})}\log\frac{1/k(\mathbf{z})}{q(v\mid\mathbf{z})}\\
&=-\log k(\mathbf{z})-\frac{1}{k(\mathbf{z})}\sum_{v\in\mathcal{C}(\mathbf{z})}\log q(v\mid\mathbf{z}).
\end{aligned}
\label{eq:proof_kl1}
\end{equation}
From Eq.~\eqref{eq:proof_q}, $\log q(v\mid\mathbf{z})=\bar{s}_{\mathrm{con}}(v,\mathbf{z})/\tau-\log Z(\mathbf{z})$. Substituting and using that $Z(\mathbf{z})$ does not depend on $v$,
\begin{equation}
\mathrm{KL}_{\mathbf{z}}
=-\log k(\mathbf{z})-\frac{1}{\tau}\,\bar{s}_{\mathrm{con,coll}}(\mathbf{z})+\log Z(\mathbf{z}),
\label{eq:proof_kl2}
\end{equation}
where $\bar{s}_{\mathrm{con,coll}}(\mathbf{z}):=\frac{1}{k(\mathbf{z})}\sum_{v\in\mathcal{C}(\mathbf{z})}\bar{s}_{\mathrm{con}}(v,\mathbf{z})$ is the mean contrastive score over the collision set, introduced only to keep the expression compact.

\paragraph{Step 3: Bound the two positive terms.}
The first term $-\log k(\mathbf{z})\le 0$ since $k(\mathbf{z})\ge1$, so only the last two terms need bounding. As each cosine lies in $[-1,1]$, both averages satisfy $\bar{s}^{\pm}(v,\mathbf{z})\in[-1,1]$, hence
$\bar{s}_{\mathrm{con}}(v,\mathbf{z})=\bar{s}^{+}-\bar{s}^{-}\in[-2,2]$. The normalizing constant thus satisfies
\begin{equation}
\begin{aligned}
Z(\mathbf{z})&=\sum_{v'\in\mathcal{V}}\exp\!\big(\bar{s}_{\mathrm{con}}(v',\mathbf{z})/\tau\big)\le N\exp(2/\tau)\\
&\Longrightarrow
\log Z(\mathbf{z})\le \log N+\frac{2}{\tau},
\end{aligned}
\label{eq:proof_logZ}
\end{equation}
and the lower bound $\bar{s}_{\mathrm{con,coll}}(\mathbf{z})\ge-2$ gives
\begin{equation}
-\frac{1}{\tau}\,\bar{s}_{\mathrm{con,coll}}(\mathbf{z})\le\frac{2}{\tau}.
\label{eq:proof_second}
\end{equation}

\paragraph{Step 4: Combine and take expectation.}
Substituting Eqs.~\eqref{eq:proof_logZ} and~\eqref{eq:proof_second} into Eq.~\eqref{eq:proof_kl2},
\begin{equation}
\begin{aligned}
\mathrm{KL}_{\mathbf{z}}
&\le -\log k(\mathbf{z})+\frac{2}{\tau}+\log N+\frac{2}{\tau}\\
&=\log\frac{N}{k(\mathbf{z})}+\frac{4}{\tau}
\le \log N+\frac{4}{\tau},
\end{aligned}
\label{eq:proof_klbound}
\end{equation}
using $k(\mathbf{z})\ge1$ in the last step. This per-realization bound holds pointwise for every $\mathbf{z}$, which is stronger than the bounded-error lemma requires because the lemma only asks for the expectation to be bounded. Taking expectations and using monotonicity gives
\begin{equation}
\mathbb{E}_{p(\mathbf{z})}\!\big[\mathrm{KL}_{\mathbf{z}}\big]\le\log N+\frac{4}{\tau}=\varepsilon(\tau).
\label{eq:proof_klexp}
\end{equation}

\paragraph{Step 5: Apply the dichotomy.}
If the premise of Lemma~\ref{lem:club_ub} holds, then case~(A) $I(\mathbf{Z};D_f)\le I_{\mathrm{vCLUB}}(\mathbf{Z};D_f)$ follows immediately. Otherwise the premise of Lemma~\ref{lem:club_err} holds, and by Eq.~\eqref{eq:proof_klexp} its hypothesis is met with $\varepsilon=\varepsilon(\tau)$, yielding case~(B) $\big|I(\mathbf{Z};D_f)-I_{\mathrm{vCLUB}}(\mathbf{Z};D_f)\big|<\varepsilon(\tau)$. Since exactly one of the two premises holds, at least one of (A) and (B) holds, which is the claim of Eq.~\eqref{eq:dichotomy}. The two displayed cases are not mutually exclusive: when $I(\mathbf{Z};D_f)\le I_{\mathrm{vCLUB}}(\mathbf{Z};D_f)$ and the gap is below $\varepsilon(\tau)$, both hold at once.
\end{proof}

\paragraph{Closed form of $I_{\mathrm{vCLUB}}$.}
For later use we record the closed form under the fixed conditional. Substituting $\log q(v\mid\mathbf{z})=\bar{s}_{\mathrm{con}}(v,\mathbf{z})/\tau-\log Z(\mathbf{z})$ into Eq.~\eqref{eq:vclub}, the $\log Z(\mathbf{z})$ terms cancel between the two expectations (both marginalize $\mathbf{z}$ under the same $p(\mathbf{z})$), leaving
\begin{equation}
\begin{aligned}
I_{\mathrm{vCLUB}}
=\frac{1}{\tau}\Big(
&\underbrace{\mathbb{E}_{p(\mathbf{z},V_{\mathrm{del}})}\!\big[\bar{s}_{\mathrm{con}}(V_{\mathrm{del}},\mathbf{z})\big]}_{\text{coupled}}\\
&-\underbrace{\mathbb{E}_{p(\mathbf{z})\pi(V_{\mathrm{del}})}\!\big[\bar{s}_{\mathrm{con}}(V_{\mathrm{del}},\mathbf{z})\big]}_{\text{independent}}
\Big).
\end{aligned}
\label{eq:proof_ivclub_expect}
\end{equation}
Under the uniform prior, writing $\mathbf{z}=\mathbf{z}_{v}$ for the realization associated with deleting $v$ and letting $a$ denote an independently sampled deletion index,
\begin{equation}
\begin{aligned}
I_{\mathrm{vCLUB}}
={}&\frac{1}{\tau N}\sum_{v\in\mathcal{V}}\bar{s}_{\mathrm{con}}(v,\mathbf{z}_v)\\
&-\frac{1}{\tau N^{2}}\sum_{v'\in\mathcal{V}}\sum_{a\in\mathcal{V}}\bar{s}_{\mathrm{con}}(v',\mathbf{z}_a),
\end{aligned}
\label{eq:proof_ivclub_closed}
\end{equation}
which is amenable to coordinate-wise differentiation and underlies the next proof.

\subsection{Proof of Theorem~\ref{thm:comono} (Co-monotonicity)}
\label{sec:proof_thm2}

\noindent\textbf{Theorem~\ref{thm:comono}} (Co-monotonicity)\textbf{.}
\emph{On every shared similarity coordinate, the partial derivatives of $\mathcal{L}_{\mathrm{f}}$ and $I_{\mathrm{vCLUB}}$ are sign-compatible, so the coordinate move that decreases $\mathcal{L}_{\mathrm{f}}$ does not increase $I_{\mathrm{vCLUB}}$.}

\begin{proof}
The two objectives share the similarity coordinates $\{s_u\}$, split into $s_u^{+}$ for $u\in\mathcal{F}^{+}(v_d)$ (original positive) and $s_u^{-}$ for $u\in\mathcal{F}^{-}(v_d)$ (original intra-domain negative), with $s_u=\cos(\mathbf{z}_{v_d},\mathbf{z}_u)$. We compute the sign of each partial derivative on both objectives and compare.

\paragraph{Step 1: Partials of the unlearning loss.}
Rewriting the CIE loss of Eq.~\eqref{eq:forget} as a difference of log-sum-exp terms plus the cross-domain linear term,
\begin{equation}
\begin{aligned}
\mathcal{L}_{\mathrm{f}}
={}&-\log\!\!\sum_{u\in\mathcal{F}^{-}}\!\!\exp(s_u/\tau)
+\log\!\!\sum_{u\in\mathcal{F}^{+}}\!\!\exp(s_u/\tau)\\
&-\lambda_{\mathrm{cross}}\!\!\sum_{u\in\mathcal{F}^{-}_{\mathrm{cross}}}\!\!s_u,
\end{aligned}
\label{eq:proof_lf}
\end{equation}
differentiation gives, for $u\in\mathcal{F}^{+}$ and $u\in\mathcal{F}^{-}$ respectively,
\begin{equation}
\begin{aligned}
\frac{\partial\mathcal{L}_{\mathrm{f}}}{\partial s_u^{+}}
&=\frac{1}{\tau}\cdot\frac{\exp(s_u^{+}/\tau)}{\sum_{u'\in\mathcal{F}^{+}}\exp(s_{u'}/\tau)}>0,\\
\frac{\partial\mathcal{L}_{\mathrm{f}}}{\partial s_u^{-}}
&=-\frac{1}{\tau}\cdot\frac{\exp(s_u^{-}/\tau)}{\sum_{u'\in\mathcal{F}^{-}}\exp(s_{u'}/\tau)}<0,
\end{aligned}
\label{eq:proof_lf_partials}
\end{equation}
as each factor is a strictly positive softmax weight. (Each cross-domain coordinate satisfies $\partial\mathcal{L}_{\mathrm{f}}/\partial s_u=-\lambda_{\mathrm{cross}}<0$, matching the sign of the intra-domain negatives.) Intuitively, minimizing $\mathcal{L}_{\mathrm{f}}$ pushes $v_d$ \emph{away} from its original positive (decreasing $s_u^{+}$) and \emph{toward} its original negatives (increasing $s_u^{-}$ for each negative).

\paragraph{Step 2: Partials of the surrogate.}
To allow non-reciprocal footprint sampling, define the signed coefficient $a_{vu}$ as $1/|\mathcal{F}^{+}(v)|$ if $u\in\mathcal{F}^{+}(v)$, $-1/|\mathcal{F}^{-}_{\mathrm{all}}(v)|$ if $u\in\mathcal{F}^{-}_{\mathrm{all}}(v)$, and $0$ otherwise. Differentiating Eq.~\eqref{eq:proof_ivclub_closed} then gives
\begin{equation}
\frac{\partial I_{\mathrm{vCLUB}}}{\partial s_{v_d,u}}
=\frac{(N-1)a_{v_d u}-a_{u v_d}}{\tau N^{2}}.
\label{eq:proof_ivclub_partials}
\end{equation}
Here $a_{u v_d}=0$ whenever the reverse pair is absent. For a positive coordinate, $a_{v_d u}=1$ because each node has one positive, so $(N-1)a_{v_d u}-a_{u v_d}\ge N-2\ge0$. For a negative coordinate, $a_{v_d u}=-1/|\mathcal{F}^{-}_{\mathrm{all}}(v_d)|$; since $|\mathcal{F}^{-}_{\mathrm{all}}(v_d)|\le N-1$ and $|a_{u v_d}|\le1$, the numerator is nonpositive. Consequently,
\begin{equation}
\frac{\partial I_{\mathrm{vCLUB}}}{\partial s_u^{+}}\ge 0,
\qquad
\frac{\partial I_{\mathrm{vCLUB}}}{\partial s_u^{-}}\le 0.
\label{eq:proof_ivclub_signs}
\end{equation}
The same holds on every cross-domain coordinate $s_u$ with $u\in\mathcal{F}^{-}_{\mathrm{cross}}(v_d)$: because $\bar{s}^{-}$ pools intra- and cross-domain negatives through $\mathcal{F}^{-}_{\mathrm{all}}$, a cross-domain $u$ enters $I_{\mathrm{vCLUB}}$ exactly as an intra-domain negative does, so $\partial I_{\mathrm{vCLUB}}/\partial s_u\le 0$ by the same nonnegativity argument, matching the sign $\partial\mathcal{L}_{\mathrm{f}}/\partial s_u=-\lambda_{\mathrm{cross}}<0$ derived in Step~1 for the cross-domain terms in the loss.

\paragraph{Step 3: Compare signs.}
Combining Eqs.~\eqref{eq:proof_lf_partials} and~\eqref{eq:proof_ivclub_signs}, the partials are sign-compatible on every shared coordinate, exactly as summarized in Table~\ref{tab:comono}. Thus, a change in one coordinate that lowers $\mathcal{L}_{\mathrm{f}}$ can only lower $I_{\mathrm{vCLUB}}$ or leave its value unchanged.
\end{proof}

\paragraph{Scope of the result.}
An update to the adapter parameters $\Delta$ can change several similarities $s_u$ at once. The coordinate-wise inequalities in Eq.~\eqref{eq:proof_ivclub_signs} alone cannot determine the overall change in the surrogate.

\paragraph{Connection to the information bottleneck.}
Theorem~\ref{thm:controlled} relates $I_{\mathrm{vCLUB}}$ to the forgetting term $I(\mathbf{Z};D_f)$ in Eq.~\eqref{eq:rep_uib} through an upper bound in case~A or a finite approximation error in case~B. Theorem~\ref{thm:comono} identifies the corresponding directions for node deletion. Decreasing similarity to the original positive or increasing similarity to an original negative lowers the CIE loss without increasing the surrogate when the remaining similarities are held fixed.

\section{Experiment Settings}
\label{sec:exp_setting}

This section specifies the data coverage, source-target construction, baseline adaptation, and evaluation protocols used in Section~\ref{sec:exp}. The statistics of the evaluation graphs are reported in Table~\ref{tab:datasets}. The source composition of each transfer task is stated below.

\begin{table*}[t]
\centering
\resizebox{\linewidth}{!}{
\begin{tabular}{llrrrrr}
\toprule
\textbf{Domain} & \textbf{Dataset} & \textbf{\# Nodes} & \textbf{\# Edges} & \textbf{\makecell[r]{Feature \\ Dimension}} & \textbf{\# Classes} & \textbf{\makecell[r]{Average \\ Degree}} \\
\midrule
\multirow{4}{*}{Citation}
 & \texttt{Cora}~\cite{mccallum2000automating}       & 2,708   & 5,429     & 1,433 & 7  & 4.01 \\
 & \texttt{CiteSeer}~\cite{giles1998citeseer}        & 3,186   & 4,277     & 3,703 & 6  & 2.68 \\
 & \texttt{PubMed}~\cite{sen2008collective}          & 19,717  & 44,338    & 500   & 3  & 4.50 \\
 & \texttt{ogbn-arXiv}~\cite{hu2020open}             & 169,343 & 1,166,243 & 128   & 40 & 13.77 \\
\midrule
\multirow{2}{*}{Products}
 & \texttt{ogbn-Tech}~\cite{hu2020open}              & 47,428  & 2,077,241 & 100   & 3  & 87.60 \\
 & \texttt{ogbn-Home}~\cite{hu2020open}              & 9,790   & 131,841   & 100   & 5  & 26.93 \\
\midrule
Web Page & \texttt{Wiki-CS}~\cite{mernyei2020wikics} & 11,701 & 216,123 & 300 & 10 & 36.94 \\
\bottomrule
\end{tabular}
}
\caption{Statistics of the seven graph datasets grouped by semantic domain. Average degree is computed uniformly as $2|\mathcal{E}|/|\mathcal{V}|$ from the reported graph statistics.}
\label{tab:datasets}
\end{table*}

\subsection{Datasets}
\label{sec:appendix_datasets}

Our benchmark collection is designed to vary the two factors that make unlearning difficult for a multi-domain GFM: the scale of the pre-training graph and the semantics carried by its relations. It contains four citation graphs (\texttt{Cora}~\cite{mccallum2000automating}, \texttt{CiteSeer}~\cite{giles1998citeseer}, \texttt{PubMed}~\cite{sen2008collective}, and \texttt{ogbn-arXiv}~\cite{hu2020open}), two Amazon co-purchase graphs (\texttt{ogbn-Tech} and \texttt{ogbn-Home}~\cite{hu2020open}), and one hyperlink graph (\texttt{Wiki-CS}~\cite{mernyei2020wikics}). Thus, the same evaluation suite covers relations formed by citations, consumer behavior, and web navigation instead of treating all graphs as semantically interchangeable.

The collection also spans markedly different computational regimes. At one end, \texttt{Cora} and \texttt{CiteSeer} provide compact graphs with high-dimensional sparse text features. At the other, \texttt{ogbn-arXiv} and \texttt{ogbn-Tech} test whether unlearning remains practical when the graph contains hundreds of thousands of nodes or millions of edges. \texttt{PubMed}, \texttt{ogbn-Home}, and \texttt{Wiki-CS} fill the intermediate range while changing the feature and label distributions. Table~\ref{tab:datasets} reports the exact graph sizes, feature dimensions, and class counts. We use the node labels only in downstream few-shot evaluation. Multi-domain pre-training and unlearning do not access them.

\subsection{Cross-Dataset and Cross-Domain Configurations}
\label{sec:appendix_transfer}

We separate transfer across graph instances from transfer across semantic domains. In every configuration, the target graph is excluded from pre-training and appears only in downstream evaluation, preventing target-specific information from entering the shared encoder.

\textbf{Cross-dataset transfer.}
Each target shares a semantic domain with at least one source graph, so the shift is primarily between datasets. We list each target followed by its source graphs:
\texttt{Cora} $\leftarrow$ \{\texttt{CiteSeer}, \texttt{PubMed}, \texttt{ogbn-Home}, \texttt{Wiki-CS}\},
\texttt{CiteSeer} $\leftarrow$ \{\texttt{Cora}, \texttt{PubMed}, \texttt{ogbn-Home}, \texttt{Wiki-CS}\},
\texttt{PubMed} $\leftarrow$ \{\texttt{Cora}, \texttt{CiteSeer}, \texttt{ogbn-Home}, \texttt{Wiki-CS}\}, and
\texttt{ogbn-Tech} $\leftarrow$ \{\texttt{Cora}, \texttt{CiteSeer}, \texttt{PubMed}, \texttt{ogbn-Home}, \texttt{Wiki-CS}\}. We use five sources for \texttt{ogbn-Tech} and four for each of the other targets.

\textbf{Cross-domain transfer.}
Here the source collection excludes the target's semantic domain, creating a stronger change in relation semantics as well as feature and label distributions. We use:
\texttt{ogbn-Home} $\leftarrow$ \{\texttt{Cora}, \texttt{CiteSeer}, \texttt{PubMed}, \texttt{Wiki-CS}\},
\texttt{Wiki-CS} $\leftarrow$ \{\texttt{Cora}, \texttt{CiteSeer}, \texttt{PubMed}, \texttt{ogbn-Home}\}, and
\texttt{ogbn-arXiv} $\leftarrow$ \{\texttt{ogbn-Home}, \texttt{ogbn-Tech}\}.
These settings test whether deletion preserves both transfer within familiar domains and generalization across relation types.

\subsection{Compared Methods}
\label{sec:appendix_baselines}

We compare \modelname~with retraining and five representative post-hoc graph-unlearning baselines. We made every effort to include representative baselines whose unlearning mechanisms either natively support or can be consistently adapted to all three deletion granularities considered in this work, namely node, edge, and node-feature deletion. All five post-hoc methods start from the same multi-domain pre-trained checkpoint, receive the same deletion requests, and use the same attack procedures. The downstream utility comparison includes the three methods whose adapted updates alter downstream target representations: Gradient Ascent, ScaleGUN, and MEGU.

\begin{itemize}[leftmargin=*]
    \item \textbf{Ori} is the original multi-domain pre-trained model before receiving an unlearning request. It provides the upper reference for retained utility and the non-forgetting reference for privacy attacks.
    \item \textbf{Retrain} discards the requested nodes, edges, or node features and retrains the model from scratch on the remaining pre-training data. It is treated as the standard unlearned model, although it incurs the highest computational cost.
    \item \textbf{Gradient Ascent (GA)} reverses the original training objective on the deletion set. This post-hoc update may disrupt knowledge that the deleted and retained data share.
    \item \textbf{GNNDelete}~\cite{gnndelete} uses deletion operators to transform representations associated with the forgetting set while constraining the remaining representations.
    \item \textbf{GraphEditor}~\cite{grapheditor} supports efficient unlearning by editing graph representations.
    \item \textbf{ScaleGUN}~\cite{scalegun} is a scalable method for certified graph unlearning that aims to approximate the effect of retraining.
    \item \textbf{MEGU}~\cite{megu} uses mutual evolution to balance forgetting with knowledge retention.
\end{itemize}

Methods originally developed for a single graph are adapted to the same multi-domain backbone. For a fair comparison, their updates are applied to the parameters associated with the affected source collection, while their original forgetting and retention mechanisms are preserved. Under these adaptations, the deletion artifacts produced by GNNDelete and GraphEditor remain tied to the source graph on which training and unlearning are performed and do not alter representations on a held-out target graph. They are therefore included in all forgetting evaluations but omitted from the utility comparison, consistent with Section~\ref{sec:exp}. For all methods, we select hyperparameters that preserve downstream utility while matching the forgetting performance of Retrain as closely as possible on the validation set.

\subsection{Implementation Details}
\label{sec:appendix_implementation}

\subsubsection{Multi-Domain Pre-training.}
For each configuration in Section~\ref{sec:appendix_transfer}, we jointly train the shared GCN, domain prompts, and low-rank adapters on the source graphs. Domain-specific projections map node features to $d_{\mathrm{in}}=50$ dimensions. The two-layer GCN produces $d=256$ features per node. For each anchor, we store one positive neighbor and $M=50$ non-neighbors from the block-diagonal graph. This total includes both intra-domain and cross-domain negatives. Only the former enter the denominator of Eq.~\eqref{eq:pretrain_infonce}. The registry preserves both sets for subsequent unlearning.

We optimize the pre-training objective with Adam using a learning rate of $10^{-5}$ and no weight decay. Training runs for at most 10,000 epochs with early stopping of 50 epochs. The adapter bottleneck rank is $r=16$. Consistent with the main text, $\tau$ is the shared contrastive temperature used by both pre-training and CIE; unless varied in the sensitivity analysis, $\tau=1.0$. All source orders, sampled contrastive tuples, and domain offsets are stored with the checkpoint so that the same footprint can be recovered during unlearning.

\subsubsection{Unlearning Requests.}
We evaluate the following three types of deletion requests separately.
\begin{itemize}[leftmargin=*]
    \item \textbf{Node deletion} removes approximately $5\%$ of the source nodes together with their incident edges.
    \item \textbf{Edge deletion} removes approximately $5\%$ of the source edges while retaining both endpoints. Deleted edges are sampled from the source-edge set without requiring them to appear as stored positive pairs; edge-level CIE therefore uses both endpoints of every requested edge.
    \item \textbf{Node-feature deletion} selects approximately $5\%$ of the source nodes and replaces each selected vector with its domain mean, preserving the graph topology.
\end{itemize}
Each granularity uses an independently sampled deletion set. Ori, Retrain, all baselines, and \modelname~share exactly the same request within each configuration.

For \modelname, the shared GCN, domain prompts, and unaffected-domain adapters remain frozen. We optimize only the low-rank adapters implicated by the deletion request: for node and node-feature deletion, these are the domains represented in the contrastive footprint; for edge deletion, this is the domain containing the deleted endpoints. Unless otherwise stated, unlearning uses Adam for 200 steps with learning rate $10^{-5}$, $\tau=1.0$, $\beta=3\times10^{-5}$, a two-hop affected neighborhood ($L=2$), and rank $r=16$. The CIE loss is averaged across requests in a deletion batch. TIA targets are computed by a frozen forward pass on the graph after applying the corresponding deletion request.

\subsubsection{Few-Shot Downstream Evaluation.}
We evaluate representation utility using $C$-way 1-shot node classification. For every class, one labeled node is sampled as support and the remaining evaluation nodes form the query set. The pre-trained model is frozen and only the lightweight downstream prompt $\phi$ is optimized; the parameter-free prototype classifier is recomputed from the current support embeddings. We use Adam with learning rate $10^{-3}$ for at most 400 steps and early stopping with patience 50. We pre-sample 20 independent support/query splits and report mean accuracy and standard deviation. Ori, Retrain, the three utility-reporting baselines, and \modelname~all use the same fixed splits.

\subsection{Evaluation Metrics and Attack Protocols}
\label{sec:appendix_metrics}

\subsubsection{Utility Preservation.}
Downstream node-classification accuracy measures how much transferable information remains after unlearning. Because deletion changes the pre-training corpus, Retrain is the primary reference for a faithful unlearned model, while Ori indicates the utility available before unlearning. We report the absolute accuracies of Ori and Retrain, and, for each utility-reporting post-hoc method, the gap to Retrain at the same granularity.

GNNDelete and GraphEditor are omitted from the utility-preservation experiment because of limitations imposed by their model-specific designs. Their unlearning artifacts, such as deletion operators, masks, or graph-representation corrections, are bound to the graph on which training and unlearning are performed and can only act on representations from that graph. Concretely, if a method is trained and unlearned on dataset A, these artifacts cannot be applied to a separate downstream dataset B; representations and predictions on B are therefore unaffected by the corresponding unlearning operation. Consequently, GNNDelete and GraphEditor cannot produce a meaningful, measurable downstream utility change in the cross-dataset or cross-domain setting. They remain included in the forgetting-effectiveness evaluation, which measures their ability to remove target information from the affected source graphs.

\subsubsection{Forgetting Effectiveness.}
Two attacks probe residual information in the target and its neighborhood.
\begin{itemize}[leftmargin=*]
    \item \textbf{Membership Inference Attack (MIA)} constructs attack features from the representation of the forgetting target itself and predicts whether that target participated in pre-training. It directly measures membership information that remains in the target's own representation.
    \item \textbf{Unlearning Inversion Attack (UIA)} uses partial representation information retained by surrounding nodes or the local neighborhood to infer information associated with the forgetting target. It measures whether target information remains indirectly recoverable through graph dependencies.
\end{itemize}
Both attacks use the area under the receiver operating characteristic (ROC) curve, abbreviated as AUC. An AUC close to $0.5$ indicates that the attack is close to random guessing. Since graph structure and finite-sample retraining can make Retrain deviate slightly from $0.5$, we evaluate fidelity by the absolute attack gap
\begin{equation}
    \Delta_{\mathrm{Atk}}=\left|\mathrm{AUC}_{\mathrm{method}}-\mathrm{AUC}_{\mathrm{Retrain}}\right|.
\end{equation}
where ``Atk'' abbreviates attack. Lower $\Delta_{\mathrm{Atk}}$ indicates that the post-hoc model more closely matches exact retraining. For each target and deletion granularity, we construct attack features in the same way and use the same evaluation split for all methods.

\subsubsection{Unlearning Efficiency.}
We measure wall-clock time from the start of post-hoc optimization until MIA AUC reaches its retrain-level plateau. This criterion measures time to effective forgetting rather than merely time per optimization step. We use the same data configuration and evaluation pipeline to time all methods.

\subsection{Detailed Settings for the Research Questions}
\label{sec:appendix_rq_settings}

\subsubsection{Settings for RQ1: Utility Preservation.}
RQ1 evaluates Ori, the granularity-specific Retrain model, the three utility-reporting post-hoc methods, and \modelname~on all seven downstream targets. Node, edge, and node-feature requests are evaluated separately using the fixed 1-shot protocol described above. Table~\ref{tab:RQ1_1} reports this utility comparison across all three deletion granularities.

\subsubsection{Settings for RQ2: Forgetting Effectiveness.}
RQ2 applies MIA and UIA to all seven targets. The main text reports both attacks under node deletion in Table~\ref{tab:forgetting_node}. Edge-deletion results are reported in Tables~\ref{tab:mia_edge} and~\ref{tab:uia_edge}, and node-feature-deletion results are reported in Tables~\ref{tab:mia_node_feat} and~\ref{tab:uia_node_feat}. For every table, bold and underlined values denote the closest and second-closest post-hoc results to $0.5$, respectively. Retrain remains the fidelity reference.

\subsubsection{Settings for RQ3: Unlearning Efficiency.}
We conduct the efficiency comparison on four graphs spanning different sizes and domains: \texttt{Cora}, \texttt{PubMed}, \texttt{ogbn-Home}, and \texttt{ogbn-arXiv}. In Figure~\ref{fig:efficiency}, we estimate time to plateau using the first crossing of a near-plateau threshold. Checkpoint selection in the main experiments also considers downstream utility. All methods use the same deletion ratio and attack protocol.

\subsubsection{Settings for RQ4: Hyperparameter Sensitivity.}
We vary one hyperparameter at a time on \texttt{Cora} under node deletion while keeping the others at their default values. We search over the following values
\begin{equation}
\begin{aligned}
\beta &\in \{10^{-6},10^{-5},3\times10^{-5},10^{-4}\},\\
\tau &\in \{0.1,0.5,1.0,2.0,4.0\},\\
L &\in \{1,2,3,4\},\\
r &\in \{4,8,16,32\}.
\end{aligned}
\end{equation}
Here, $\beta$ controls retention strength, $\tau$ determines the sharpness of contrastive erasure, $L$ specifies the topology-aware anchoring range, and $r$ controls adapter capacity. The default configuration is $\beta=3\times10^{-5}$, $\tau=1.0$, $L=2$, and $r=16$.

\subsubsection{Settings for RQ5: Ablation Study.}
We conduct ablations on \texttt{Cora} and \texttt{CiteSeer} under node deletion. All variants use the same checkpoint, deletion set, downstream split, and optimization budget as the full model.
\begin{itemize}[leftmargin=*]
    \item \textbf{\modelname~(\textit{w/o} CIE)} replaces CIE with direct gradient ascent on the original pre-training loss.
    \item \textbf{\modelname~(\textit{w/o} TIA)} sets $\beta=0$ to disable representation anchoring after deletion.
    \item \textbf{\modelname~(\textit{w/o} PIB)} removes adapter confinement and updates the shared GCN parameters during unlearning.
\end{itemize}
We report downstream accuracy together with MIA AUC so that each component is judged on both forgetting and utility rather than on either side alone.

\refstepcounter{section}
\label{sec:additional_results}

\begin{table*}[t]
\centering
\resizebox{0.92\textwidth}{!}{
\begin{tabular}{l ccccccc}
\toprule
& \multicolumn{4}{c}{Cross-Dataset} & \multicolumn{3}{c}{Cross-Domain} \\
\cmidrule(lr){2-5} \cmidrule(lr){6-8}
\textbf{Downstream} & CR & CS & PM & Tech & Home & Wiki & arXiv \\
\cmidrule(lr){1-8}
\textbf{Source} & \makecell{CS, PM,\\Home, Wiki} & \makecell{CR, PM,\\Home, Wiki} & \makecell{CR, CS,\\Home, Wiki} & \makecell{CR, CS, PM,\\Home, Wiki} & \makecell{CR, CS,\\PM, Wiki} & \makecell{CR, CS,\\PM, Home} & \makecell{Home,\\Tech} \\
\midrule
Ori & 0.660 & 0.634 & 0.664 & 0.651 & 0.751 & 0.682 & 0.640 \\
Retrain & 0.487 & 0.512 & 0.517 & 0.484 & 0.474 & 0.492 & 0.504 \\
\midrule
Gradient Ascent & 0.633 & 0.558 & 0.621 & 0.596 & 0.745 & 0.672 & 0.582 \\
GNNDelete & 0.604 & 0.564 & 0.583 & 0.592 & 0.712 & 0.637 & 0.580 \\
GraphEditor & 0.588 & \underline{0.546} & 0.568 & 0.570 & 0.690 & 0.626 & 0.549 \\
ScaleGUN & \textbf{0.551} & 0.556 & \textbf{0.507} & \underline{0.518} & \underline{0.661} & \underline{0.584} & \underline{0.506} \\
MEGU & 0.575 & 0.550 & 0.578 & 0.573 & 0.701 & 0.612 & 0.538 \\
\midrule
\textbf{\modelname} & \underline{0.559} & \textbf{0.514} & \underline{0.513} & \textbf{0.505} & \textbf{0.510} & \textbf{0.485} & \textbf{0.502} \\
\bottomrule
\end{tabular}
}
\caption{MIA attack AUC under edge deletion on seven target datasets. For each target, the model is jointly pre-trained on the listed \textbf{Source} datasets with the target excluded, and then evaluated after edge-level unlearning. Values closer to 0.5 indicate more effective unlearning. Among post-hoc methods, bold marks the AUC closest to 0.5 and underlining marks the second closest.}
\label{tab:mia_edge}
\end{table*}

\begin{table*}[t]
\centering
\resizebox{0.92\textwidth}{!}{
\begin{tabular}{l ccccccc}
\toprule
& \multicolumn{4}{c}{Cross-Dataset} & \multicolumn{3}{c}{Cross-Domain} \\
\cmidrule(lr){2-5} \cmidrule(lr){6-8}
\textbf{Downstream} & CR & CS & PM & Tech & Home & Wiki & arXiv \\
\cmidrule(lr){1-8}
\textbf{Source} & \makecell{CS, PM,\\Home, Wiki} & \makecell{CR, PM,\\Home, Wiki} & \makecell{CR, CS,\\Home, Wiki} & \makecell{CR, CS, PM,\\Home, Wiki} & \makecell{CR, CS,\\PM, Wiki} & \makecell{CR, CS,\\PM, Home} & \makecell{Home,\\Tech} \\
\midrule
Ori & 0.715 & 0.686 & 0.733 & 0.727 & 0.708 & 0.673 & 0.672 \\
Retrain & 0.489 & 0.518 & 0.525 & 0.511 & 0.523 & 0.497 & 0.543 \\
\midrule
Gradient Ascent & 0.604 & 0.648 & 0.669 & 0.657 & 0.663 & 0.652 & 0.608 \\
GNNDelete & 0.626 & 0.621 & 0.646 & 0.630 & 0.649 & 0.626 & \textbf{0.558} \\
GraphEditor & 0.591 & 0.606 & 0.622 & 0.609 & 0.625 & 0.615 & 0.594 \\
ScaleGUN & 0.605 & 0.578 & 0.607 & \underline{0.585} & \underline{0.601} & 0.598 & 0.581 \\
MEGU & \underline{0.541} & \underline{0.532} & \underline{0.587} & 0.618 & 0.613 & \textbf{0.519} & \underline{0.560} \\
\midrule
\textbf{\modelname} & \textbf{0.516} & \textbf{0.517} & \textbf{0.537} & \textbf{0.514} & \textbf{0.524} & \underline{0.528} & 0.566 \\
\bottomrule
\end{tabular}
}
\caption{UIA attack AUC under edge deletion on seven target datasets. For each target, the model is jointly pre-trained on the listed \textbf{Source} datasets with the target excluded, and then evaluated after edge-level unlearning. Values closer to 0.5 indicate more effective unlearning. Among post-hoc methods, bold marks the AUC closest to 0.5 and underlining marks the second closest.}
\label{tab:uia_edge}
\end{table*}

\begin{table*}[t]
\centering
\resizebox{0.92\textwidth}{!}{
\begin{tabular}{l ccccccc}
\toprule
& \multicolumn{4}{c}{Cross-Dataset} & \multicolumn{3}{c}{Cross-Domain} \\
\cmidrule(lr){2-5} \cmidrule(lr){6-8}
\textbf{Downstream} & CR & CS & PM & Tech & Home & Wiki & arXiv \\
\cmidrule(lr){1-8}
\textbf{Source} & \makecell{CS, PM,\\Home, Wiki} & \makecell{CR, PM,\\Home, Wiki} & \makecell{CR, CS,\\Home, Wiki} & \makecell{CR, CS, PM,\\Home, Wiki} & \makecell{CR, CS,\\PM, Wiki} & \makecell{CR, CS,\\PM, Home} & \makecell{Home,\\Tech} \\
\midrule
Ori & 0.692 & 0.724 & 0.704 & 0.734 & 0.726 & 0.713 & 0.728 \\
Retrain & 0.519 & 0.493 & 0.493 & 0.530 & 0.521 & 0.542 & 0.512 \\
\midrule
Gradient Ascent & 0.677 & 0.668 & 0.548 & 0.660 & 0.687 & 0.681 & 0.693 \\
GNNDelete & 0.651 & 0.656 & 0.547 & 0.639 & 0.662 & 0.671 & 0.680 \\
GraphEditor & 0.631 & 0.628 & 0.557 & 0.620 & 0.635 & 0.645 & 0.659 \\
ScaleGUN & \underline{0.593} & \underline{0.584} & \underline{0.518} & \underline{0.564} & \underline{0.594} & \underline{0.605} & \underline{0.613} \\
MEGU & 0.630 & 0.615 & 0.539 & 0.616 & 0.638 & 0.630 & 0.653 \\
\midrule
\textbf{\modelname} & \textbf{0.522} & \textbf{0.509} & \textbf{0.511} & \textbf{0.538} & \textbf{0.524} & \textbf{0.551} & \textbf{0.515} \\
\bottomrule
\end{tabular}
}
\caption{MIA attack AUC under node-feature deletion on seven target datasets. For each target, the model is jointly pre-trained on the listed \textbf{Source} datasets with the target excluded, and then evaluated after node-feature-level unlearning. Values closer to 0.5 indicate more effective unlearning. Bold and underline denote the closest and second closest results to 0.5 among post-hoc unlearning methods, respectively.}
\label{tab:mia_node_feat}
\end{table*}

\begin{table*}[t]
\centering
\resizebox{0.92\textwidth}{!}{
\begin{tabular}{l ccccccc}
\toprule
& \multicolumn{4}{c}{Cross-Dataset} & \multicolumn{3}{c}{Cross-Domain} \\
\cmidrule(lr){2-5} \cmidrule(lr){6-8}
\textbf{Downstream} & CR & CS & PM & Tech & Home & Wiki & arXiv \\
\cmidrule(lr){1-8}
\textbf{Source} & \makecell{CS, PM,\\Home, Wiki} & \makecell{CR, PM,\\Home, Wiki} & \makecell{CR, CS,\\Home, Wiki} & \makecell{CR, CS, PM,\\Home, Wiki} & \makecell{CR, CS,\\PM, Wiki} & \makecell{CR, CS,\\PM, Home} & \makecell{Home,\\Tech} \\
\midrule
Ori & 0.698 & 0.720 & 0.707 & 0.738 & 0.723 & 0.714 & 0.720 \\
Retrain & 0.538 & 0.514 & 0.533 & 0.523 & 0.510 & 0.508 & 0.545 \\
\midrule
Gradient Ascent & 0.679 & 0.674 & 0.677 & 0.678 & 0.695 & 0.685 & 0.668 \\
GNNDelete & 0.655 & 0.652 & 0.662 & 0.676 & 0.677 & 0.665 & 0.681 \\
GraphEditor & 0.636 & 0.635 & 0.646 & 0.641 & 0.668 & 0.647 & 0.658 \\
ScaleGUN & 0.617 & 0.619 & 0.628 & 0.618 & 0.647 & 0.627 & 0.638 \\
MEGU & \underline{0.556} & \underline{0.535} & \underline{0.551} & \underline{0.529} & \underline{0.582} & \textbf{0.511} & \textbf{0.546} \\
\midrule
\textbf{\modelname} & \textbf{0.541} & \textbf{0.513} & \textbf{0.537} & \textbf{0.526} & \textbf{0.547} & \underline{0.518} & \underline{0.549} \\
\bottomrule
\end{tabular}
}
\caption{UIA attack AUC under node-feature deletion on seven target datasets. For each target, the model is jointly pre-trained on the listed \textbf{Source} datasets with the target excluded, and then evaluated after node-feature-level unlearning. Values closer to 0.5 indicate more effective unlearning. Bold and underline denote the closest and second closest results to 0.5 among post-hoc unlearning methods, respectively.}
\label{tab:uia_node_feat}
\end{table*}

\section*{\thesection\quad Additional Results}

We report MIA and UIA results for edge and node-feature deletion using the experimental protocol in Appendix~\ref{sec:exp_setting}. Together with the node-deletion results in Table~\ref{tab:forgetting_node}, these results cover all three deletion granularities.

\subsection{Forgetting under Edge Deletion}
\label{sec:additional_edge}

Tables~\ref{tab:mia_edge} and~\ref{tab:uia_edge} evaluate whether deleting approximately $5\%$ of source edges removes their detectable influence after contrastive training and message passing.

\textbf{MIA.}
In Table~\ref{tab:mia_edge}, \modelname~is closest to $0.5$ on five of seven targets and has a mean Retrain gap of 0.0206, versus 0.0619 for ScaleGUN, the strongest competing average. ScaleGUN leads the distance-to-$0.5$ ranking on \texttt{Cora} and \texttt{PubMed}, although on \texttt{PubMed} the gap to Retrain is 0.004 for \modelname~and 0.010 for ScaleGUN.

\textbf{UIA.}
In Table~\ref{tab:uia_edge}, \modelname~again leads on five targets, with a mean Retrain gap of 0.0140 versus 0.0520 for the next-best average, MEGU. MEGU and GNNDelete lead on \texttt{Wiki-CS} and \texttt{ogbn-arXiv}, respectively. Together, both attacks support erasing endpoint traces with CIE while TIA stabilizes their message-passing neighborhood.

\subsection{Forgetting under Node-Feature Deletion}
\label{sec:additional_feature}

We isolate attribute information by replacing selected vectors with their domain mean while holding topology fixed.

\textbf{MIA.}
In Table~\ref{tab:mia_node_feat}, \modelname~is closest to $0.5$ on all seven targets and has a mean Retrain gap of 0.0086, versus 0.0659 for the next-best baseline, ScaleGUN. Its gap is only 0.003 on \texttt{Cora}, \texttt{ogbn-Home}, and \texttt{ogbn-arXiv}.

\textbf{UIA.}
In Table~\ref{tab:uia_node_feat}, \modelname~leads on five targets and has a mean Retrain gap of 0.0089, versus 0.0199 for MEGU. MEGU slightly leads on \texttt{Wiki-CS} and \texttt{ogbn-arXiv}.

Across the four tables, \modelname~leads 22 of 28 dataset--attack combinations and has the smallest mean Retrain gap in every table. These results support the complementary roles of CIE, TIA, and adapter-confined PIB across all three types of deletion requests.

\section{Related Work Discussions}
\label{sec:related_work_add}

\subsection{Multi-Domain Graph Foundation Models}
\label{sec:related_work_add_gfm}

Graph Foundation Models (GFMs) seek reusable representations that transfer across graph datasets, tasks, and domains~\cite{liu2025graph}. For text-free multi-domain learning, source graphs may differ simultaneously in feature spaces and topology. MDGPT uses domain tokens and prompt-based adaptation to integrate graphs with incompatible features~\cite{yu2024text}, while SAMGPT introduces structure tokens together with holistic and domain-specific prompts for adaptation to unseen graphs~\cite{samgpt2025}. Other recent GFMs pursue transferable graph vocabularies or unified task interfaces, including computation-tree vocabularies~\cite{wang2024gft}, Riemannian structural vocabularies~\cite{sun2025riemanngfm}, cross-domain graph pre-training~\cite{zhao2024all}, and unified graph classification across tasks~\cite{liu2024one}. Later GFMs build on this work by combining multi-domain pre-training with downstream prompting.

Recent work provides more explicit control over cross-domain transfer. MDGFM balances features and topology and refines noisy structures to align topological patterns~\cite{wang2025multidomain}. BRIDGE learns domain-invariant aligners, selectively assembles source knowledge with a lightweight mixture of experts, and derives a spectral generalization bound~\cite{yuan2025how}. However, these methods assume that the pre-training corpus remains valid after deployment. When a node, edge, or feature must be removed, its influence may already be distributed across the shared encoder, domain prompts, contrastive pairs, and representations in other domains.

This dependency makes GFM unlearning different from ordinary adaptation. Retraining discards the computational benefit of the foundation model, whereas unrestricted post-hoc updates can damage the shared space responsible for transfer. GFM-UIB addresses this problem by operating directly on the learned representations. For each deletion request, the shared GCN and all domain prompts remain fixed. Only the low-rank adapters in the domains affected by that request receive an update.

\subsection{Graph Machine Unlearning}
\label{sec:related_work_add_gu}

Graph unlearning removes the influence of requested nodes, edges, or features from a trained graph model. Unlike independent examples, graph objects interact through message passing, so one deletion can alter the receptive fields of many retained nodes. Existing methods fall into two broad groups. One seeks certified or exact removal. The other approximates the effect of deletion by editing learned representations.

\textbf{Certified and exact methods.}
Early graph unlearning formalizes node removal as a graph-specific deletion problem with dependencies induced by message passing~\cite{chen2022graph}. CGU controls deletion-induced feature mixing for decoupled models such as SGC and GPR~\cite{cgu}. GraphEditor obtains closed-form updates for a linear-GNN representation model~\cite{grapheditor}, and Projector removes node-feature information by projecting parameters onto a subspace irrelevant to the forget set~\cite{projector}. Certified Edge Unlearning and IDEA extend certifiable removal to edge updates and flexible certified frameworks~\cite{wu2023certified,dong2024idea}, while ScaleGUN further bounds errors from approximate propagation, scaling certified node-, edge-, and feature-unlearning to very large graphs~\cite{scalegun}. These guarantees rely on linear predictors, convex objectives, decoupled propagation, or bounds on approximation errors. They therefore do not directly cover the non-convex objective used for contrastive pre-training across domains.

\textbf{Approximate methods.}
Approximate graph unlearning methods edit representations or parameters without exact retraining. GIF uses influence functions for general graph unlearning~\cite{wu2023gif}, GNNDelete attaches layer-wise deletion operators and optimizes Deleted Edge Consistency and Neighborhood Influence to edit affected representations~\cite{gnndelete}, and MEGU couples predictive and unlearning modules so that utility and forgetting evolve jointly for multiple request types~\cite{megu}. Recent variants explore partial retraining, community-level correction, and corrective unlearning~\cite{zhang2024graph,li2025community,kolipaka2025cognac}. Benchmark and auditing studies further expose practical gaps in efficiency, utility, forgetting, and privacy leakage after unlearning~\cite{fan2026opengu,jaingraph,zhang2026imprint}. These methods support expressive backbones or realistic evaluation, but their losses operationally encourage selected outputs to change without bounding the deleted information remaining in the representation. They also target a single graph, where modifying the backbone does not need to preserve a representation space shared across domains.

GFM-UIB bridges these families without requiring a linear backbone or a convex training objective. CIE connects a contrastive forgetting loss to a controlled mutual-information surrogate, TIA anchors retained nodes to post-deletion representations, and PIB confines the update to low-rank adapters. The guarantee is representation-level rather than full parameter-distribution equivalence, matching the non-convex regime required by multi-domain GFMs.

\subsection{Information Bottleneck and Representation Unlearning}
\label{sec:related_work_add_ib}

The Information Bottleneck (IB) principle compresses an input representation while preserving target-relevant information~\cite{tishby1999information}. Variational IB makes this trade-off tractable for deep networks~\cite{alemi2017deep}, while variational mutual-information estimators provide practical objectives when the underlying distributions are unknown~\cite{cheng2020club}. Recent work improves or specializes this principle through structured features~\cite{yang2025structured}, graph prototype bottlenecks~\cite{seo2023interpretable}, temporal graph bottlenecks~\cite{seo2024self}, and subgraph-conditioned graph pre-training~\cite{lee2025pre}. This compression and preservation view naturally matches unlearning: information about the forget set should be suppressed while retained information remains useful.

Recent work begins to make this connection explicit. Unlearning Information Bottleneck employs a variational upper bound and a dynamic prior to remove systematic patterns and biases~\cite{han2024uib}. However, this formulation concerns Euclidean examples and does not model graph propagation, contrastive footprints, or cross-domain parameter sharing.

Our formulation adapts the same principle to graph-dependent representations. The forget variable is linked to the positive and negative pairs through which an object entered contrastive pre-training, whereas retention targets are recomputed after applying the deletion request. The bottleneck is realized through domain-specific low-rank adapters rather than full-model recalibration, aligning information-theoretic forgetting with the locality and shared-parameter constraints of GFMs.

\end{document}